\documentclass{article}
\usepackage{iclr2027_conference,times}

\usepackage{amsmath,amsfonts,bm}

\def\eqref#1{equation~\ref{#1}}

\def\1{\bm{1}}

\DeclareMathAlphabet{\mathsfit}{\encodingdefault}{\sfdefault}{m}{sl}
\SetMathAlphabet{\mathsfit}{bold}{\encodingdefault}{\sfdefault}{bx}{n}

\usepackage{hyperref}
\usepackage{url}
\usepackage{graphicx}
\usepackage{booktabs}
\usepackage{booktabs}
\usepackage{multirow}
\usepackage[table]{xcolor}
\definecolor{oursrow}{RGB}{226,236,250}
\usepackage{graphicx}
\usepackage{subcaption}
\usepackage{wrapfig}
\usepackage{amsmath,amssymb}
\usepackage{algorithm}
\usepackage{algpseudocode}

\usepackage{graphicx}
\usepackage{xcolor}
\definecolor{CrediRevisionBlue}{RGB}{0,70,160}

\usepackage{arydshln}

\title{Learning from Reflection: On-Policy Self-Distillation for Text-to-Image Generation}

\author{
Jiayang Sun\textsuperscript{1,2}\hspace{0.6em}%
Huaibo Huang\textsuperscript{1,2}\thanks{Corresponding author.}\hspace{0.6em}%
Pin Wang\textsuperscript{1,2}\hspace{0.6em}%
Zhe Jing\textsuperscript{3}\hspace{0.6em}%
Ran He\textsuperscript{1,2}
\\[0.6em]
\textsuperscript{1} School of Artificial Intelligence, University of Chinese Academy of Sciences, Beijing, China \\
\textsuperscript{2} MAIS \& NLPR, Institute of Automation, Chinese Academy of Sciences, Beijing, China \\
\textsuperscript{3} Institute of Artificial Intelligence, Minzu University of China, Beijing, China
}

\iclrfinalcopy
\begin{document}

\maketitle

\begin{abstract}
Unified multimodal models can diagnose errors in their own generations, providing image-level feedback for text-to-image post-training. However, existing methods typically use this feedback as sparse rewards to optimize the model, making it difficult to assign credit to individual generation states across timesteps. We propose Text-to-Image On-Policy Self-Distillation (T2I-OPSD), which turns textual reflections into dense state-level supervision, providing explicit velocity correction targets to improve prompt alignment. Specifically, the current model acts as both student and self-teacher, with the latter additionally conditioned on the student's generated image and textual reflection. By matching their velocity predictions at shared student-induced states, we turn image-specific feedback into dense directional supervision that shapes the student's velocity field for subsequent prompt-only generation. Furthermore, to stabilize supervision as the student evolves, we use reference-centered residual distillation to interpolate self-teacher predictions with those of a frozen prompt-only reference. We evaluate T2I-OPSD on multiple text-to-image benchmarks, achieving leading performance in compositional generation without additional sampling steps or inference memory.
\end{abstract}
\section{Introduction}
\label{sec:intro}

Text-to-image generation has developed along two broad directions: dedicated diffusion and flow-based generators~\citep{ddpm,flowmatching,rectifiedflow,sd3,flux}, and unified multimodal models (UMMs)~\citep{bagel,chameleon,emu3,janus,showo}. By integrating visual understanding and image generation, UMMs enable the same model to synthesize an image, inspect it, and reason about how to correct it. This integration creates an opportunity to turn a model's understanding of its own outputs into feedback for improving generation.

Leveraging their visual understanding and reasoning capabilities, UMMs support semantic planning before generation~\citep{t2ir1,gotr1} and reflective refinement afterward~\citep{alphagrpo,irg}. For post-training, most existing methods use self-evaluation to construct rewards from image alignment, object-level quality, or verifiable answers~\citep{unirl,srum,suder,gvu,alphagrpo}. However, these rewards provide sparse feedback on completed images, making it difficult to assign credit to individual generation states across timesteps. The key challenge is therefore to translate reflections on generation errors into dense state-level supervision. By providing explicit velocity correction targets across noise levels, such supervision guides how predictions should change at individual states and enables the model to internalize corrective feedback into its parameters for subsequent prompt-only generation.

Therefore, we introduce Text-to-Image On-Policy Self-Distillation (T2I-OPSD), which turns reflective feedback into dense state-level velocity supervision across timesteps to improve prompt alignment in prompt-only generation. Given a prompt $c$, the current student generates an image $\hat{x}_0$ and then produces a textual reflection $r$ on it. The image and reflection $(\hat{x}_0,r)$ serve as privileged context for a self-teacher that shares the student's current parameters. Using this context together with the prompt $c$, the self-teacher predicts velocity at the same student-induced query state $x_t$ as the prompt-only student. We then train the student to match these reflection-conditioned predictions, internalizing the corrective feedback in its velocity field for subsequent prompt-only generation.

As training progresses, the student's generation distribution evolves, changing the images and textual reflections that constitute the self-teacher's privileged context, which we term endogenous privilege. Our fixed-input evaluation shows that teacher corrections yield positive average ImageReward gains on initial student outputs but negative gains on later student outputs. Continued distillation from such ineffective corrective targets can degrade the student, whose subsequent generations in turn change the supervision. We refer to this potential feedback-driven coupled degradation as co-drift. To mitigate this risk, we introduce reference-centered residual distillation, which anchors the supervision target to a frozen reference. We form the target by interpolating between the predictions of the frozen reference and the reflection-conditioned self-teacher, retaining reflective corrections while limiting deviation from the reference prediction. T2I-OPSD retains only the prompt-only student at deployment and requires no additional sampling steps or inference memory.

We evaluate T2I-OPSD on multiple text-to-image benchmarks, achieving leading performance in compositional generation. Notably, T2I-OPSD outperforms AlphaGRPO~\citep{alphagrpo} with self-reflective refinement (SRR) even under prompt-only conditioning. Specifically, T2I-OPSD improves GenEval~\citep{geneval} from $76.77$ for our reproduced BAGEL baseline to $85.04$ and achieves $88.77$ on DPG-Bench~\citep{ella}, surpassing AlphaGRPO ($86.05$) and AlphaGRPO+SRR ($85.90$).

Our contributions are threefold:
\begin{itemize}
    \item We introduce T2I-OPSD, which converts predictions conditioned on a self-generated image and reflection into dense velocity supervision at shared student-induced query states, internalizing reflective feedback into model parameters to improve prompt-only generation.
    \item We formalize endogenous privilege and analyze the associated risk of co-drift when corrective supervision becomes ineffective. To address this, we introduce reference-centered residual distillation to stabilize training.
    \item We demonstrate that T2I-OPSD achieves leading performance across multiple text-to-image benchmarks without additional sampling steps or inference memory.
\end{itemize}

\begin{figure*}[t]
    \centering
    \includegraphics[width=\textwidth]{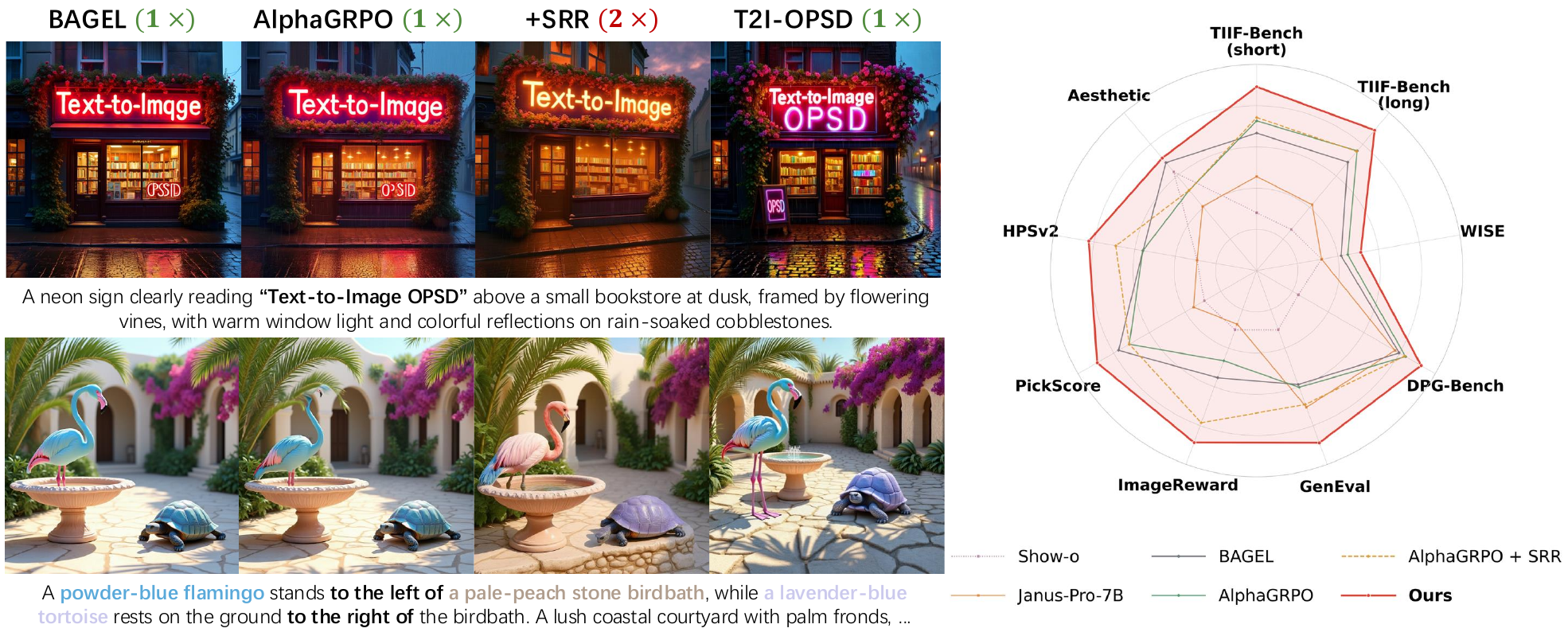}
    \caption{\textbf{Performance overview.} T2I-OPSD improves generation quality and prompt alignment without additional inference overhead. $1\times$ and $2\times$ denote the number of image-generation rounds at inference. +SRR denotes AlphaGRPO with self-reflective refinement.}
    \label{fig:teaser}
    \vspace{-3mm}
\end{figure*}

\section{Related Work}
\label{sec:related}

\subsection{Post-Training for Text-to-Image Generation}
\label{subsec:t2i-rl}

Post-training improves prompt alignment in diffusion and flow-based generators~\citep{sd3,flux} through reward and preference optimization~\citep{ddpo,dpok,diffusiondpo,flowgrpo,dancegrpo,iapo,diffusionnft}. Unified multimodal models (UMMs)~\citep{chameleon,emu3,janus,transfusion,showo,bagel,metaqueries,omnigen2} extend this paradigm to generation planning, joint understanding-generation alignment, and self-evaluation~\citep{t2ir1,gotr1,lvrpo,unirl,srum,suder,gvu,asksolvegenerate}. AlphaGRPO and R3 leverage textual reflection for regeneration and editing~\citep{alphagrpo,r3}, whereas RA-GRPO internalizes numerical trajectory corrections through counterfactual local supervision~\citep{ragrpo}. REST reuses reward-scored teacher trajectories for few-step distillation~\citep{rest}. T2I-OPSD instead uses textual reflection as teacher-side conditioning for local velocity supervision.

\subsection{On-Policy (Self-)Distillation}
\label{subsec:opd-opsd}

On-policy distillation trains on student-generated states, while privileged-context self-distillation creates teacher advantage through additional conditioning~\citep{opsd}. DiffusionOPD matches local teacher transitions along student trajectories~\citep{diffusionopd}, while Flow-OPD integrates multiple experts with manifold-anchor regularization~\citep{flowopd}. STEP-OPD further extrapolates teacher velocities relative to a frozen base and aligns the direction and magnitude of internal representation changes~\citep{stepopd}. D-OPSD uses paired target images as privileged context to continually tune few-step models through same-model distillation on student trajectories~\citep{dopsd}, whereas Any-OPD connects heterogeneous models through output-representation matching~\citep{anyopd}. DiffusionOPSD constructs detached intermediate clean-output targets using reward gradients around behavior-policy anchors~\citep{diffusionopsd}. T2I-OPSD instead matches reflection-conditioned velocities from a same-parameter self-teacher at shared student-induced query states, using the student's own image and reflection.
\section{Methods}
\label{sec:method}

\begin{figure*}[t]
    \centering
    \includegraphics[width=\textwidth]{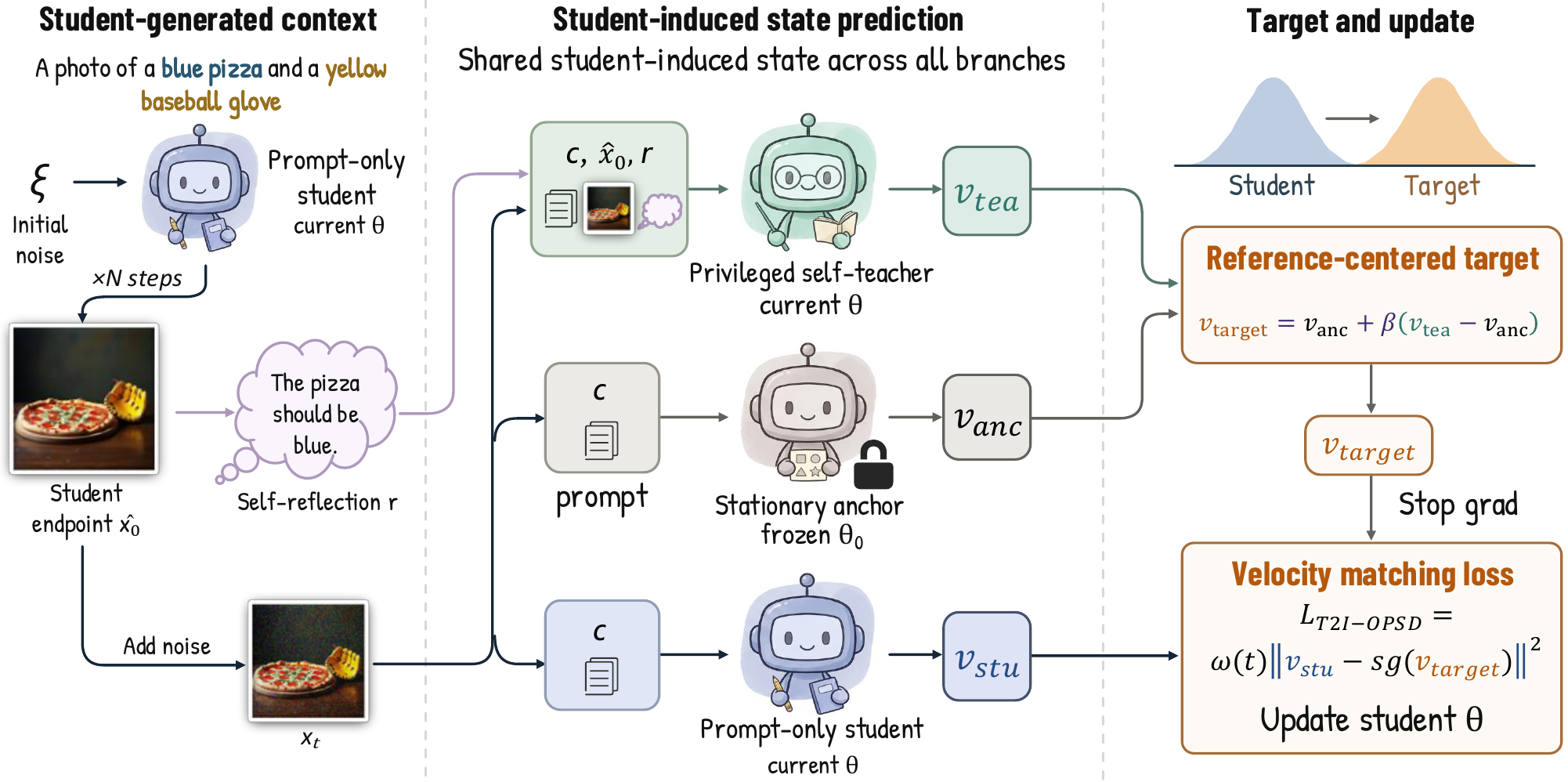}
    \caption{\textbf{Overview of T2I-OPSD.} The prompt-only student generates an endpoint image, and the same model then produces a textual reflection on it. Using the image and textual reflection as privileged context, the self-teacher predicts velocities at the same student-induced states as the student. We then interpolate these predictions with those of a frozen reference to form the supervision target.}
    \label{fig:pipeline}
\end{figure*}

We introduce Text-to-Image On-Policy Self-Distillation (T2I-OPSD), a framework that converts a UMM's reflection-conditioned predictions into dense velocity supervision for prompt-only text-to-image generation. First, we instantiate the method from a UMM capable of diagnosing generation errors and revising its output accordingly (Section~\ref{subsec:reflection-privilege}). Next, we condition the self-teacher on privileged image and textual reflection and distill its velocity predictions into the prompt-only student at shared student-induced states (Section~\ref{subsec:same-state-velocity-distillation}). We then analyze the cross-step feedback induced by endogenous privilege and discuss how ineffective teacher corrections can contribute to co-drift (Section~\ref{subsec:endogenous-privilege}). Finally, we introduce reference-centered residual distillation to stabilize training by interpolating between self-teacher and frozen prompt-only reference predictions (Section~\ref{subsec:residual-target}).

\subsection{Reflection as a Source of Privileged Supervision}
\label{subsec:reflection-privilege}

Our method builds on a UMM with self-reflective refinement (SRR) capabilities, which enable it to diagnose discrepancies between a generated image and the prompt through textual reflection and revise the image accordingly. Prior work has equipped BAGEL~\citep{bagel} with these capabilities through reinforcement learning~\citep{alphagrpo} and supervised fine-tuning~\citep{irg} to correct attribute and spatial-relation errors and improve prompt alignment. In this refinement process, the generated image provides visual context, while the textual reflection provides feedback on discrepancies between the image and the prompt. We use both components as privileged context to guide the self-teacher's velocity predictions, providing corrective targets for the prompt-only student.

T2I-OPSD does not elicit SRR from scratch, but directly uses the publicly released AlphaGRPO checkpoint~\citep{alphagrpo} as a reflection-capable initialization.

\subsection{Student-Induced State Velocity Distillation}
\label{subsec:same-state-velocity-distillation}

\paragraph{Forward-Resampled Transition Matching}
T2I-OPSD matches local transitions under two conditioning contexts at shared student-induced states. Conditioned on a prompt $c\sim\mathcal{D}$, the prompt-only student generates an endpoint image $\hat{x}_0$ from Gaussian noise $\xi$, and the same model then produces a textual reflection $r$ on this image.
\begin{equation}
\begin{aligned}
    \xi &\sim \mathcal{N}(0,I),
    & \hat{x}_0 &= \operatorname{Sample}_{\theta}(\xi;c),
    & r &= \mathcal{R}_{\theta}(c,\hat{x}_0).
\end{aligned}
\end{equation}
Let $q_\theta(\cdot\mid c)$ denote the resulting endpoint distribution, with student and teacher contexts defined as $c_S=c$ and $c_T=(c,\hat{x}_0,r)$, respectively.
To compare their local transitions at a shared student-induced state, we forward-noise the current student endpoint as $x_t=\alpha_t\hat{x}_0+\sigma_t\epsilon$.
At this state, $p_\theta^\Delta(\cdot\mid x_t,t,c_B)$ denotes the local transition kernel from $t$ to $t-\Delta$ under context $c_B\in\{c_S,c_T\}$.
Matching the transitions under these two contexts gives the objective
\begin{equation}
\label{eq:t2i-opsd-transition-kl}
\begin{aligned}
    \mathcal{L}_{\mathrm{T2I\text{-}OPSD}}^{\mathrm{KL}}
    &=
    \mathbb{E}_{
        \substack{
            c\sim\mathcal{D},\,
            \hat{x}_0\sim q_\theta(\cdot\mid c),\\
            t\sim p(t),\,
            \epsilon\sim\mathcal{N}(0,I)
        }
    }
    \left[
        \mathrm{KL}
        \left(
            p_\theta^\Delta(\cdot\mid x_t,t,c_S)
            \,\middle\|\,
            p_\theta^\Delta(\cdot\mid x_t,t,c_T)
        \right)
    \right].
\end{aligned}
\end{equation}
For rectified flow, $\alpha_t=1-t$ and $\sigma_t=t$. The two transition kernels in Eq.~\ref{eq:t2i-opsd-transition-kl} use the same parameters $\theta$ and differ only in their conditioning contexts. During optimization, the transition conditioned on $c_T$ is treated as a stop-gradient target.

Forward resampling requires only the endpoint $\hat{x}_0$, avoids caching the reverse trajectory, and decouples endpoint generation from distillation-state construction, making the method compatible with different ODE, SDE, or accelerated samplers. Furthermore, AlphaGRPO provides more reliable reflective corrections when regenerating images with independently sampled noise, as detailed in App.~\ref{subsec:forward-resampling}. Therefore, we draw $\epsilon$ independently of the initial sampling noise $\xi$ so that the student-induced state is not tied to the original rollout seed.

\paragraph{From Transition KL to Velocity Distillation}
Under a local Gaussian transition parameterization, a velocity prediction $v_B$ under context $c_B$ induces the one-step transition
\begin{equation}
\label{eq:t2i-opsd-local-transition}
\begin{aligned}
    p_\theta^\Delta(\cdot\mid x_t,t,c_B)
    &=
    \mathcal{N}
    \left(
        \cdot\,;
        a_t x_t+b_t v_B,
        \tau_t^2 I
    \right),
    \qquad
    (c_B,v_B)
    \in
    \left\{
        (c_S,v_{\mathrm{stu}}),
        (c_T,v_{\mathrm{tea}})
    \right\}.
\end{aligned}
\end{equation}
Here, $a_t$ and $b_t$ are shared transition coefficients,
and $\tau_t>0$ is the shared transition standard deviation,
with their dependence on $\Delta$ suppressed.
The student and teacher velocities are
\begin{equation}
\begin{aligned}
    v_{\mathrm{stu}}&=v_\theta(x_t,t\mid c_S),
    \qquad
    v_{\mathrm{tea}}=v_\theta(x_t,t\mid c_T).
\end{aligned}
\end{equation}
Because the two conditional transitions share the same state, noise schedule, and covariance, their local KL depends only on the difference between the transition means:
\begin{equation}
\label{eq:t2i-opsd-kl-to-velocity}
\begin{aligned}
    \mathrm{KL}
    \left(
        p_\theta^\Delta(\cdot\mid x_t,t,c_S)
        \,\middle\|\,
        p_\theta^\Delta(\cdot\mid x_t,t,c_T)
    \right)
    &=
    \underbrace{
        \frac{b_t^2}{2\tau_t^2}
    }_{\omega(t)}
    \left\|
        v_{\mathrm{stu}}-v_{\mathrm{tea}}
    \right\|^2.
\end{aligned}
\end{equation}
The transition objective in Eq.~\ref{eq:t2i-opsd-transition-kl} therefore reduces to the trainable student-induced state velocity-distillation loss
\begin{equation}
\label{eq:t2i-opsd-dense}
\begin{aligned}
    \mathcal{L}_{\mathrm{OPSD}}
    &=
    \mathbb{E}_{
        \substack{
            c\sim\mathcal{D},\,
            \hat{x}_0\sim q_\theta(\cdot\mid c),\\
            t\sim p(t),\,
            \epsilon\sim\mathcal{N}(0,I)
        }
    }
    \left[
        \omega(t)
        \left\|
            v_\theta(x_t,t\mid c_S)
            -
            \operatorname{sg}
            \left[
                v_\theta(x_t,t\mid c_T)
            \right]
        \right\|^2
    \right].
\end{aligned}
\end{equation}
Forward resampling determines where distillation is applied, while the reflection-conditioned branch provides a candidate corrective velocity at each shared student-induced state. Sampling $t$ across noise levels turns reflection on completed images into dense state-level supervision across timesteps. Compared with supervised fine-tuning on fixed image datasets, online distillation keeps corrective supervision aligned with the student's evolving generation distribution and focuses learning on errors in its current outputs.

\subsection{Endogenous Privilege and Co-Drift}
\label{subsec:endogenous-privilege}

\paragraph{Exogenous Supervision and Fixed Criteria}

\begin{wrapfigure}{r}{0.48\columnwidth}
  \centering
  \vspace{-0.5em}
  \includegraphics[width=\linewidth]{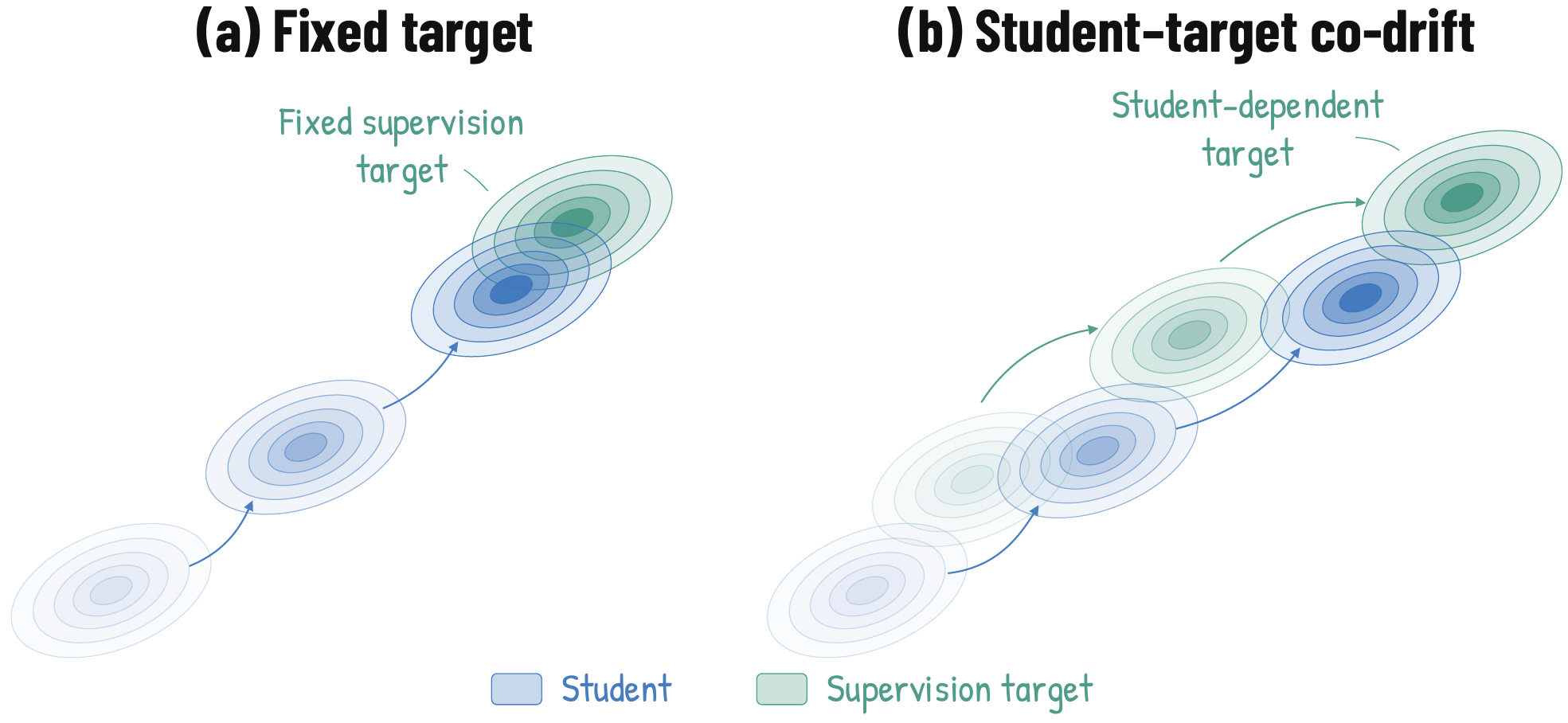}
  \caption{Independently trained teachers define student-independent criteria. T2I-OPSD's privileged context evolves with the student distribution, creating a feedback loop.}
  \label{fig:drift}
  \vspace{-1em}
\end{wrapfigure}

Many reinforcement learning and OPD/OPSD methods define supervision using external rewards, fixed references, or independently trained teachers~\citep{dancegrpo,flowgrpo,diffusionnft,diffusionopd,flowopd,dopsd}. As the student distribution evolves, this external anchor maintains a consistent supervision criterion, supporting stable optimization. We refer to this supervision as \emph{exogenous privilege}, as illustrated in Fig.~\ref{fig:drift} (a).

\paragraph{Endogenous Privilege and Target Refresh}
In T2I-OPSD, the current student generates the image and reflection that form the self-teacher's privileged context. At optimization step $k$, the parameters $\theta_k$ determine these inputs and the induced state. To track their changes, we hold $c$, $\xi$, $t$, and $\epsilon$ fixed across adjacent steps and write
\begin{equation}
\label{eq:t2i-opsd-endogenous-state}
\begin{aligned}
    \hat{x}_{0,k}
    &=
    \operatorname{Sample}_{\theta_k}(\xi;c),
    \qquad
    x_{t,k}
    =
    \alpha_t\hat{x}_{0,k}+\sigma_t\epsilon,
    \qquad
    r_k
    =
    \mathcal{R}_{\theta_k}(c,\hat{x}_{0,k}).
\end{aligned}
\end{equation}
We collect these dependencies in the self-teacher function $\mathcal{F}_\theta$ and denote the target at step $k$ by $T_k$:
\begin{equation}
\label{eq:t2i-opsd-endogenous-target}
\begin{aligned}
    \mathcal{F}_{\theta}
    \left(
        \hat{x}_0;c,t,\epsilon
    \right)
    &=
    v_{\theta}
    \left(
        \alpha_t\hat{x}_0+\sigma_t\epsilon,
        t
        \mid
        c,
        \hat{x}_0,
        \mathcal{R}_{\theta}(c,\hat{x}_0)
    \right),
    \qquad
    T_k
    =
    \mathcal{F}_{\theta_k}
    \left(
        \hat{x}_{0,k};c,t,\epsilon
    \right).
\end{aligned}
\end{equation}
During each optimization step, the stop-gradient operation in Eq.~\ref{eq:t2i-opsd-dense} holds $T_k$ fixed. After the student update, both the parameters and student-generated inputs change. By adding and subtracting $\mathcal{F}_{\theta_k}(\hat{x}_{0,k+1};c,t,\epsilon)$, we decompose the target change exactly as
\begin{equation}
\label{eq:t2i-opsd-target-refresh}
\begin{aligned}
    T_{k+1}-T_k
    &=
    \underbrace{
        \mathcal{F}_{\theta_{k+1}}
        \left(
            \hat{x}_{0,k+1};c,t,\epsilon
        \right)
        -
        \mathcal{F}_{\theta_k}
        \left(
            \hat{x}_{0,k+1};c,t,\epsilon
        \right)
    }_{\text{shared-parameter refresh}}
    \\
    &\quad+
    \underbrace{
        \mathcal{F}_{\theta_k}
        \left(
            \hat{x}_{0,k+1};c,t,\epsilon
        \right)
        -
        \mathcal{F}_{\theta_k}
        \left(
            \hat{x}_{0,k};c,t,\epsilon
        \right)
    }_{\text{student-endpoint-induced target refresh}}.
\end{aligned}
\end{equation}
The first term compares the teacher predictions before and after the shared-parameter update using the same student-generated image $\hat{x}_{0,k+1}$, capturing changes in both textual reflection generation and teacher velocity prediction. The second holds $\theta_k$ fixed and captures changes in the state, visual context, and textual reflection induced by the new student output.
Thus, the self-teacher's velocity target changes with the student's generations even at fixed parameters. We call this joint dependence of the supervised state and privileged context on the student \emph{endogenous privilege}.
This decomposition characterizes cross-step target dependence, whose implications for training stability depend on the effectiveness of the resulting supervision.

\paragraph{Positive Feedback and Co-Drift}
Endogenous privilege creates a cross-step feedback loop. A student update changes its generation distribution, which refreshes $\hat{x}_{0,k}$, $r_k$, and $x_{t,k}$ in subsequent iterations. The refreshed state and context then change the teacher target, and the updated target drives the next student update. Repeated target refreshes can therefore couple the evolution of the student with that of its supervision signal, as illustrated in Fig.~\ref{fig:drift} (b). Stop-gradient blocks within-step gradient flow through the target but does not break this cross-step feedback loop.

As the student distribution evolves, reflection-conditioned corrections can lose their advantage over the student's own outputs. The teacher's ability to improve earlier student outputs does not guarantee that its corrections remain beneficial as the student improves. Continued distillation nevertheless encourages the student to match these corrective targets, even when their benefit has diminished. When such targets become detrimental, continued distillation can degrade the student, whose altered outputs in turn change subsequent supervision. We refer to this potential feedback-driven coupled degradation as co-drift. We investigate this mechanism through fixed-input correction evaluation in Section~\ref{sec:teacher-correction}.

\subsection{Reference-Centered Residual Distillation}
\label{subsec:residual-target}

To stabilize supervision as the privileged context evolves, we anchor the target to the model's initial generation behavior. We leverage a frozen copy of the reflection-capable initialization $\theta_0$ as a prompt-only reference. At the current student-induced state $x_t$, its velocity is
\begin{equation}
\label{eq:t2i-opsd-anchor}
    v_{\mathrm{anc}}(x_t,t\mid c)
    =
    v_{\theta_0}(x_t,t\mid c).
\end{equation}
We combine the reflection-conditioned self-teacher with the frozen prompt-only reference to construct the final supervision target:
\begin{equation}
\label{eq:t2i-opsd-target}
    v_{\mathrm{target}}
    =
    v_{\mathrm{anc}}
    +
    \beta\left(v_{\mathrm{tea}}-v_{\mathrm{anc}}\right),
    \qquad
    \beta\in[0,1].
\end{equation}
Here, $v_{\mathrm{tea}}=v_\theta(x_t,t\mid c,\hat{x}_0,r)$ is the reflection-conditioned self-teacher prediction, and $\beta$ balances the self-teacher correction against the frozen prompt-only reference. 
The reference pulls the target toward the initial prompt-only dynamics, limiting its deviation from the frozen reference while retaining the teacher's corrective contribution.

\paragraph{Training Objective.}
The velocity matching objective in Eq.~\ref{eq:t2i-opsd-dense} motivates a time-dependent weighting $\omega(t)$. For practical optimization, we adapt the self-normalized $x_0$-regression objective of DiffusionNFT~\citep{diffusionnft} to velocity distillation. Rather than explicitly specifying $\omega(t)$, we convert both the student velocity and the combined target velocity into endpoint predictions. Under the rectified-flow schedule, a velocity prediction $v$ induces the corresponding $x_0$ prediction $x_t-tv$. During optimization, we keep the sampled states fixed and stop gradients through the supervision target. We then define
\begin{equation}
\label{eq:t2i-opsd-xpred}
\begin{aligned}
    x_\theta(x_t,c,t)
    &=
    x_t-t\,v_\theta(x_t,t\mid c),
    \\
    x_{\mathrm{target}}(x_t,c,t)
    &=
    \operatorname{sg}
    \left\{
        x_t-t\left[
            v_{\mathrm{anc}}
            +
            \beta\left(v_{\mathrm{tea}}-v_{\mathrm{anc}}\right)
        \right]
    \right\}.
\end{aligned}
\end{equation}
The final T2I-OPSD objective uses self-normalized endpoint-prediction regression:
\begin{equation}
\label{eq:t2i-opsd-final}
\begin{aligned}
    \mathcal{L}_{\mathrm{T2I\text{-}OPSD}}
    &=
    \mathbb{E}_{
        \substack{
            c\sim\mathcal{D},\,
            \hat{x}_0\sim q_\theta(\cdot\mid c),\\
            t\sim p(t),\,
            \epsilon\sim\mathcal{N}(0,I)
        }
    }
    \left[
        \frac{
            \left\|
                x_\theta(x_t,c,t)
                -
                x_{\mathrm{target}}(x_t,c,t)
            \right\|_2^2
        }{
            \operatorname{sg}
            \left[
                \operatorname{mean}
                \left(
                    \left|
                        x_\theta(x_t,c,t)
                        -
                        x_{\mathrm{target}}(x_t,c,t)
                    \right|
                \right)
            \right]
        }
    \right].
\end{aligned}
\end{equation}
Under rectified flow, $x_\theta(x_t,c,t)-x_{\mathrm{target}}(x_t,c,t)$ equals $-t\left(v_{\mathrm{stu}}-v_{\mathrm{target}}\right)$ up to the stop-gradient operation on the target. The velocity-to-endpoint transformation therefore introduces timestep dependence through the factor $t$, and the resulting objective regresses the prompt-only student toward the reference-centered target at student-induced states.

\paragraph{Inference.}
After training, only the prompt-only student is retained for inference. Inference requires neither textual reflection nor a second image generation. Therefore, T2I-OPSD confines reflective correction to training and preserves the sampling steps, number of forward passes, and memory requirements of the original prompt-only model at deployment.

\section{Experiments}
\label{sec:experiments}

\begin{table*}[t]
    \centering
    \caption{\textbf{Results on text-to-image benchmarks.} S and L denote short and long prompts on TIIF-Bench, respectively. IR / PS / HPS / Aes denote ImageReward, PickScore, HPSv2, and Aesthetic score computed on DrawBench generations. ``$*$'' marks results reproduced by us. ``+ SRR'' denotes inference-time self-reflective refinement. \textbf{Bold} indicates the best among UMMs.}
    \label{tab:main-results}
    \small
    \setlength{\tabcolsep}{4pt}
    \renewcommand{\arraystretch}{1.12}
    \resizebox{\textwidth}{!}{%
    \begin{tabular}{@{}l*{9}{c}@{}}
        \toprule
        Model & \multicolumn{2}{c}{TIIF-Bench $\uparrow$} & WISE $\uparrow$ & DPGBench $\uparrow$ & GenEval $\uparrow$ & \multicolumn{4}{c}{Human Preference$^{*}$ $\uparrow$} \\
        \cmidrule(lr){2-3}\cmidrule(l){7-10}
        & S & L & & & & IR & PS & HPS & Aes \\
        \midrule
        \multicolumn{10}{l}{\emph{Generation-Only Models}} \\
        SD3 Medium~\citep{sd3} & 64.79 & 64.79 & 0.39 & 84.08 & 74.00 & 0.94 & 22.47 & 0.29 & 5.41 \\
        FLUX.1-dev~\citep{flux} & 66.24 & 66.72 & 0.42 & 84.00 & 82.00 & 1.03 & 22.88 & 0.30 & 5.78 \\
        \midrule
        \multicolumn{10}{l}{\emph{Unified Multimodal Models}} \\
        Show-o~\citep{showo} & 57.34 & 59.24 & 0.35 & 67.27 & 68.00 & 0.85 & 22.00 & 0.27 & 5.62 \\
        Janus-Pro-7B~\citep{janus} & 65.38 & 61.10 & 0.33 & 84.19 & 80.00 & 0.83 & 22.09 & 0.27 & 5.47 \\
        BAGEL$^{*}$~\citep{bagel} & 74.66 & 75.42 & 0.38 & 84.93 & 76.77 & 1.02 & 22.72 & 0.29 & 5.66 \\
        \hdashline
        \multicolumn{10}{l}{\emph{BAGEL-Based Methods}} \\
        SRUM$^{*}$~\citep{srum} & 72.25 & 72.85 & 0.37 & 85.06 & 72.66 & 1.05 & 22.66 & 0.30 & \textbf{5.73} \\
        UniCorn$^{*}$~\citep{fang2026unicorn} & 74.70 & 72.90 & 0.40 & 86.83 & 82.00 & 1.12 & 22.75 & 0.30 & 5.59 \\
        BAGEL-RecA$^{*}$~\citep{xie2026reconstruction} & 77.56 & 77.70 & 0.38 & 85.29 & 82.40 & 1.05 & 22.70 & 0.29 & 5.57 \\
        Self-SpectraReward$^{*}$~\citep{huang2026read} & 80.71 & 80.91 & 0.39 & 87.55 & 84.30 & 1.10 & 22.67 & 0.29 & 5.42 \\
        AlphaGRPO$^{*}$~\citep{alphagrpo} & 76.96 & 78.19 & 0.39 & 86.05 & 77.17 & 0.96 & 22.63 & 0.29 & 5.54 \\
        \quad + SRR & 77.60 & 78.06 & -- & 85.90 & 79.59 & 1.18 & 22.63 & 0.30 & 5.54 \\
        \textbf{Ours}$^{*}$ & \textbf{83.35} & \textbf{83.28} & \textbf{0.41} & \textbf{88.77} & \textbf{85.04} & \textbf{1.25} & \textbf{22.90} & \textbf{0.31} & 5.68 \\
        \bottomrule
    \end{tabular}%
    }
    \vspace{-4mm}
\end{table*}

\begin{figure*}[t]
    \centering
    \includegraphics[width=\textwidth]{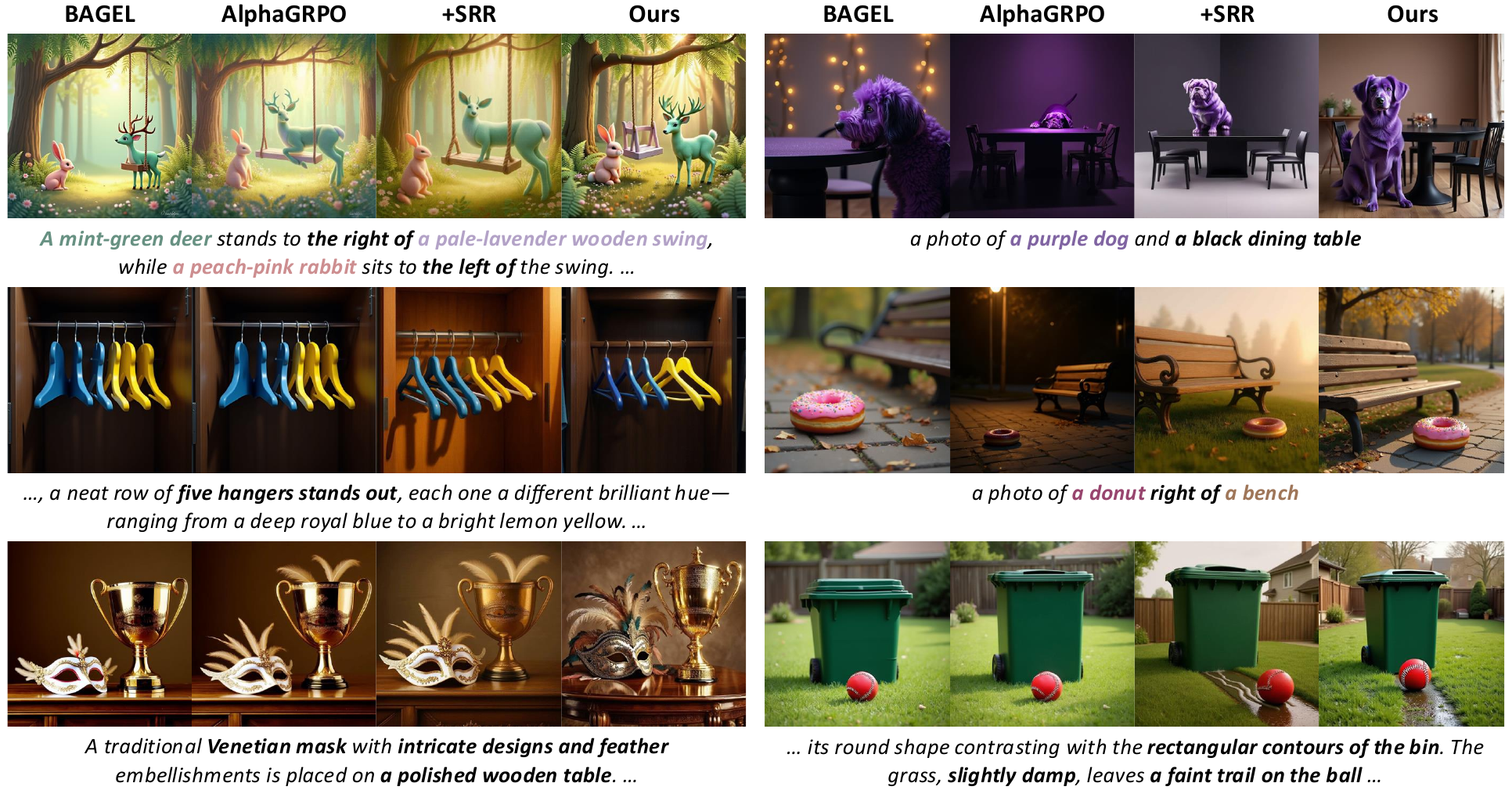}
    \caption{\textbf{Qualitative comparisons.} The examples cover complex composition, attribute binding, spatial relations, object counting, aesthetic quality, and prompt adherence. +SRR denotes AlphaGRPO with inference-time self-reflective refinement. T2I-OPSD requires only a single round of prompt-only generation, without inference-time reflection or image regeneration.}
    \label{fig:visual}
    \vspace{-2mm}
\end{figure*}

\subsection{Experimental Setup}
\label{sec:setup}

We implement T2I-OPSD on BAGEL-7B-MoT~\citep{bagel}, initialized from an AlphaGRPO-trained checkpoint~\citep{alphagrpo} with self-reflective refinement (SRR) capability. The student and self-teacher are instantiated from the same current parameters $\theta$ and differ only in conditioning context, while the anchor uses parameters $\theta_0$ frozen at the start of training. We fix the target mixing coefficient to $\beta=0.7$. Starting from a pool of visual primitives, including objects, attributes, and spatial relations, we define compositional tasks following the TIIF-Bench taxonomy~\citep{tiif} and use Qwen3-235B-A22B~\citep{qwen3} to synthesize training prompts by stochastically sampling primitives across three difficulty tiers~\citep{alphagrpo}. To avoid overlap with the prompts used during AlphaGRPO training, we independently generate a new training prompt set using the same procedure. 
Training rollouts use a resolution of $512\times512$, 40 sampling steps, and a timestep shift of 3.0. We use a text CFG scale of 4.0 for rollout generation and do not apply image CFG when computing the teacher velocity targets during distillation. All experiments are run on A100 GPUs with a learning rate of $1\times10^{-4}$, batch size of 32, and 200 optimization steps.

\paragraph{Benchmarks.}
We evaluate on four text-to-image benchmarks. GenEval~\citep{geneval} measures compositional generation; DPG-Bench~\citep{ella} measures semantic alignment under dense, long prompts; TIIF-Bench~\citep{tiif} measures instruction following under both short- and long-prompt settings; and WISE~\citep{wise} measures world-knowledge reasoning, with all WISE results evaluated under the WISE Verified protocol. Specifically, the TIIF-Bench scores in Table~\ref{tab:main-results} are taken from the benchmark's published testmini results evaluated with Qwen2.5-VL-72B~\citep{qwen25vl}. Beyond benchmark scores, we generate 200 images on DrawBench~\citep{drawbench} for each model and compute ImageReward~\citep{imagereward}, PickScore~\citep{pickscore}, HPSv2~\citep{hps}, and the aesthetic score under a unified evaluation setup to assess the trade-off between compositionality and image quality. For the BAGEL family, we use a resolution of $1024\times1024$, 50 sampling steps, and a CFG scale of 4.0. Other baselines use their official checkpoints and recommended inference configurations. T2I-OPSD performs only single-round prompt-only generation, without inference-time multi-round refinement, whereas AlphaGRPO+SRR includes an additional refinement round with an image CFG scale of 2.0.

\paragraph{Baselines.}
We compare against two groups of baselines. The first group consists of generation-only models, including SD3~\citep{sd3} and FLUX~\citep{flux}. The second group consists of unified multimodal models, including Show-o~\citep{showo}, Janus-Pro~\citep{janus}, BAGEL~\citep{bagel}, AlphaGRPO, and AlphaGRPO+SRR~\citep{alphagrpo}. To extend the comparison beyond inference-time refinement, we additionally evaluate four BAGEL-based post-training methods using their publicly released checkpoints: Self-SpectraReward~\citep{huang2026read}, UniCorn~\citep{fang2026unicorn}, BAGEL-RecA~\citep{xie2026reconstruction}, and SRUM~\citep{srum}. External baselines use their official checkpoints and officially recommended inference protocols. Unless marked as reproduced by us, benchmark scores are taken from the corresponding papers and published benchmark comparisons. We further validate T2I-OPSD on SANA~\citep{xie2024sana} with Reflect-DiT~\citep{li2025reflect} (App.~\ref{sec:sana-transfer}). Training-cost comparisons and details are provided in App.~\ref{sec:training-cost}. Detailed benchmark comparisons are provided in App.~\ref{sec:appendix-benchmark}.

\subsection{Quantitative Results}
\label{subsec:quantitative-results}

\begin{wrapfigure}{r}{0.22\textwidth}
  \vspace{-\intextsep}
  \centering
  \includegraphics[width=\linewidth]{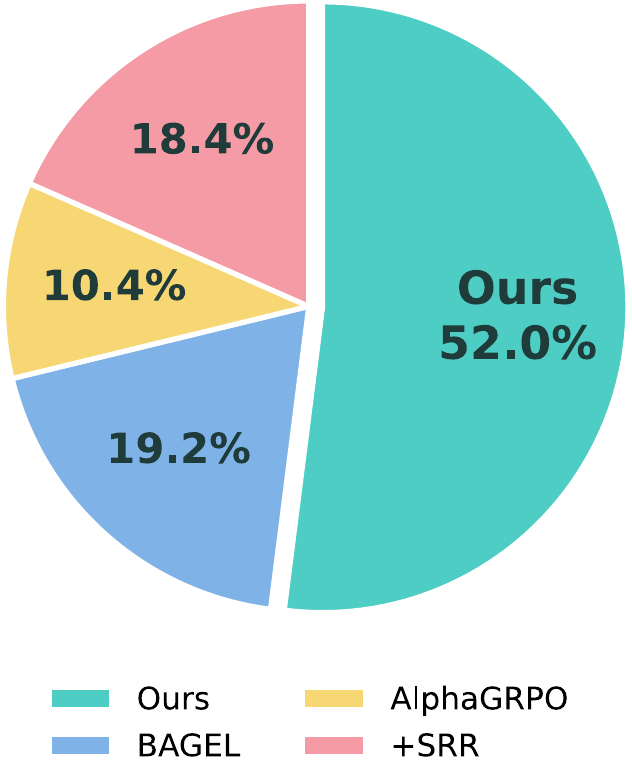}

\caption{User Study.}
\label{fig:user_study}
\vspace{-\intextsep}
\end{wrapfigure}

As shown in Table~\ref{tab:main-results}, T2I-OPSD delivers broad improvements on compositional generation benchmarks, achieving $83.35/83.28$ on TIIF-Bench-S/L, $88.77$ on DPG-Bench, and $85.04$ on GenEval, all of which are the best results among the compared methods. Relative to the same-backbone AlphaGRPO model, these scores represent gains of $6.39/5.09$, $2.72$, and $7.87$ points, respectively. Moreover, T2I-OPSD remains consistently ahead of AlphaGRPO+SRR despite requiring no inference-time refinement. These improvements also extend to comparisons with four additional BAGEL-based post-training methods: Self-SpectraReward, UniCorn, BAGEL-RecA, and SRUM. Compared with Self-SpectraReward, the strongest of these baselines on the above benchmarks, T2I-OPSD improves TIIF-Bench-S/L by $2.64/2.37$ percentage points, DPG-Bench by $1.22$ points, and GenEval by $0.74$ points. Under the unified DrawBench evaluation, T2I-OPSD further achieves the highest ImageReward, PickScore, and HPSv2 scores while maintaining an Aesthetic score comparable to BAGEL. Overall, T2I-OPSD substantially strengthens compositional alignment in single-round generation without compromising model-based preference quality.

\paragraph{User study.}
We further evaluate human preference by comparing BAGEL, AlphaGRPO, AlphaGRPO+SRR, and T2I-OPSD. We recruit 20 participants, each of whom evaluates 50 randomly selected image sets and selects their preferred image among the four methods, yielding 1,000 judgments. All participants provided informed consent before the evaluation, and the study has received ethics approval. As shown in Fig.~\ref{fig:user_study}, T2I-OPSD receives 52.0\% of the votes, compared with 19.2\% for BAGEL, 10.4\% for AlphaGRPO, and 18.4\% for AlphaGRPO+SRR. These results demonstrate a clear human preference for our method, despite requiring no inference-time refinement.

\subsection{Qualitative Results}
\label{subsec:qualitative-results}
Fig.~\ref{fig:visual} presents qualitative comparisons of T2I-OPSD with BAGEL, AlphaGRPO, and AlphaGRPO+SRR.
In the complex composition example, T2I-OPSD jointly satisfies color and spatial constraints by placing a mint-green deer to the right of a pale-lavender wooden swing and a peach-pink rabbit to its left.
T2I-OPSD clearly renders the attribute combination of a purple dog and a black dining table and places the donut to the right of the bench, a spatial relation that AlphaGRPO also achieves after SRR.
In the counting example, all three baselines produce extra hangers, whereas T2I-OPSD satisfies the requested count of five.
For richer natural scenes, our method also renders fine mask ornamentation and detailed metal and wood textures.
These examples complement the quantitative results by illustrating compositional alignment alongside visually detailed image synthesis.
Unlike AlphaGRPO+SRR, T2I-OPSD obtains these results in a single round of prompt-only generation, without textual reflection or image regeneration at inference.

\begin{figure*}[t]
    \centering
    \begin{subfigure}[b]{0.33\textwidth}
        \centering
        \includegraphics[width=\linewidth]{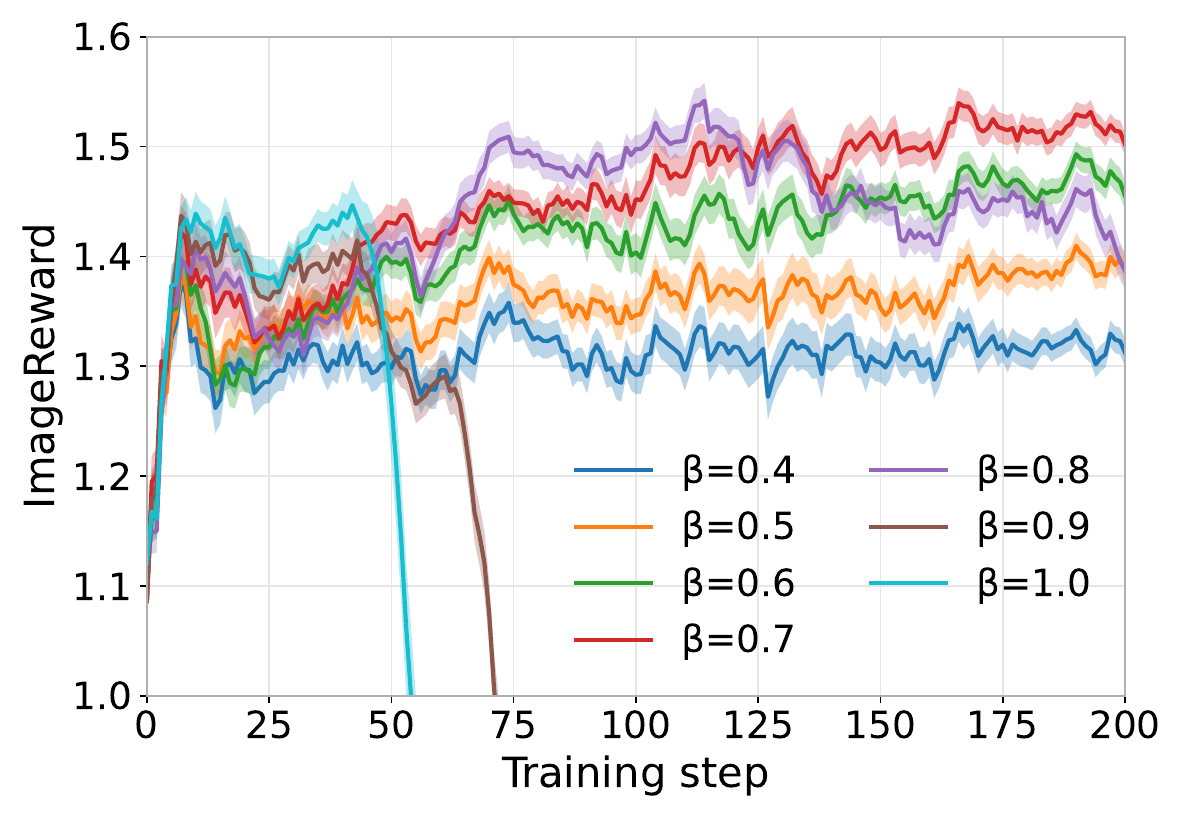}
        \caption{Residual weight $\beta$.}
        \label{fig:ablation-beta}
    \end{subfigure}\hfill
    \begin{subfigure}[b]{0.33\textwidth}
        \centering
        \includegraphics[width=\linewidth]{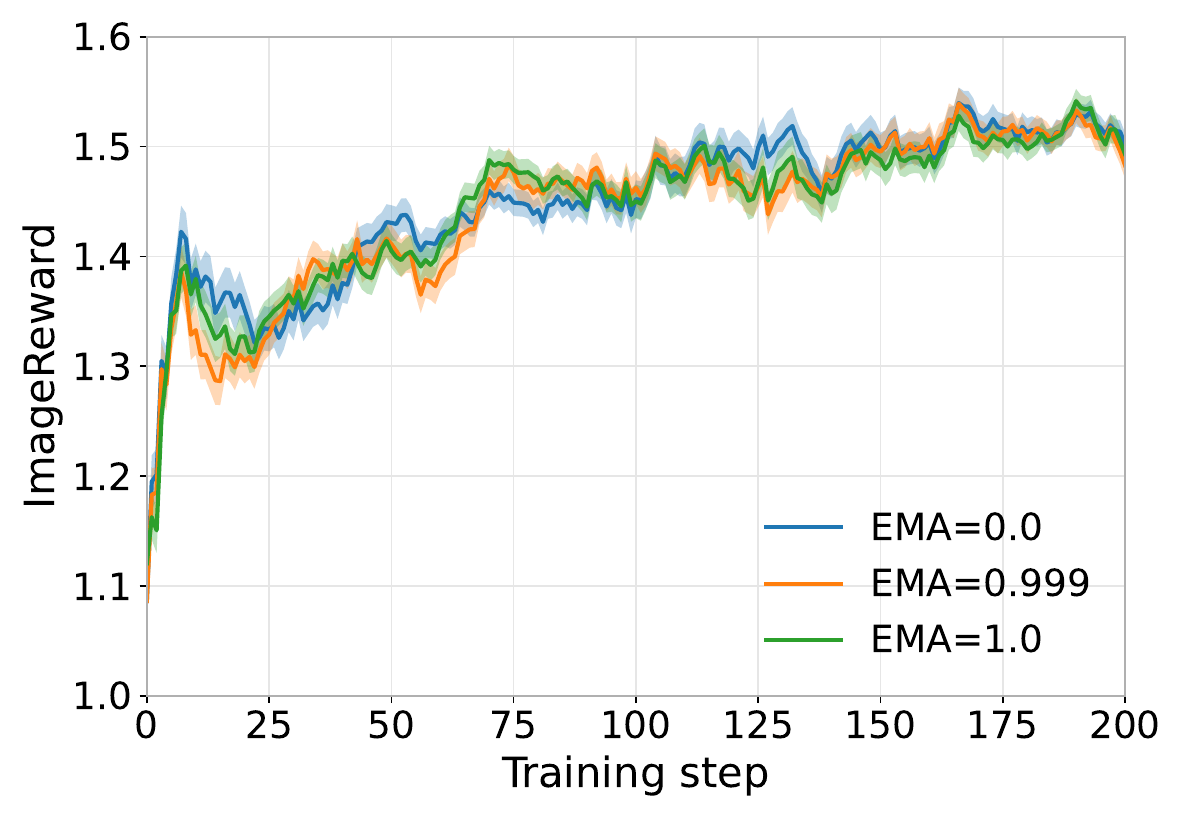}
        \caption{Teacher update strategy.}
        \label{fig:ablation-ema}
    \end{subfigure}\hfill
    \begin{subfigure}[b]{0.33\textwidth}
        \centering
        \includegraphics[width=\linewidth]{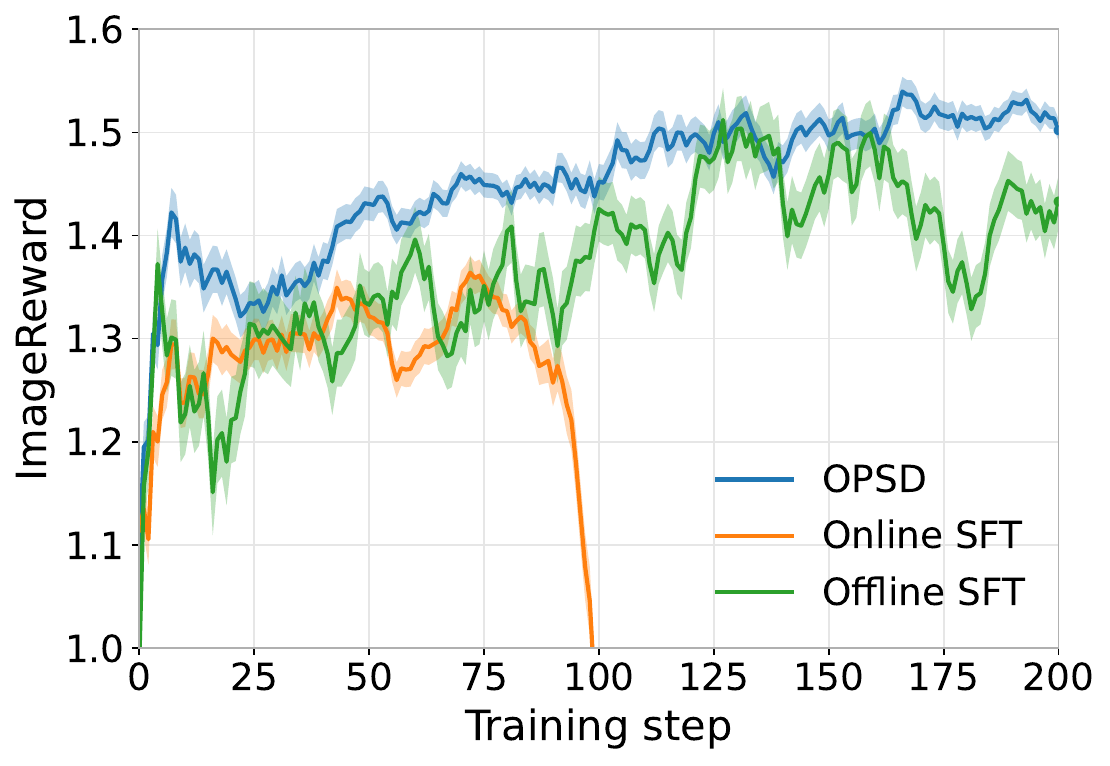}
        \caption{Comparison with SFT.}
        \label{fig:ablation-sft}
    \end{subfigure}
    \caption{Training dynamics of T2I-OPSD under different residual weights and teacher update strategies, and comparison with online and offline SFT.}
    \label{fig:training-dynamics}
    \vspace{-2mm}
\end{figure*}

\subsection{Ablation Studies and Analysis}
\label{sec:ablation}

We ablate the residual weight $\beta$ and the teacher update strategy, and compare against SFT on teacher-refined images (Fig.~\ref{fig:training-dynamics}). 
We further examine the timestep weighting induced by self-normalized endpoint regression in App.~\ref{sec:timestep-credit-assignment}. Throughout these experiments, we monitor the student's first-turn generation quality using ImageReward and assess the teacher's relative corrective advantage through teacher win rates (App.~\ref{sec:teacher-win-rate}), which generally decline over training. These scores are used only for monitoring and do not enter the training objective or sample selection.

\paragraph{Residual weight.}
As shown in Fig.~\ref{fig:training-dynamics} (a), increasing $\beta$ does not improve performance monotonically: smaller weights limit the gains from privileged supervision, whereas larger weights yield early improvements but are followed by more pronounced late-stage degradation. We adopt $\beta = 0.7$ as the default setting based on its better overall performance. App.~\ref{sec:teacher-win-rate} further shows that $\beta = 0.9$ and $1.0$ exhibit faster early declines in teacher win rate, whereas $\beta = 0.7$ slows this decline and retains higher win rates. 
By limiting the target's deviation from the frozen reference, moderate anchoring moderates the influence of teacher corrections. Empirically, it prolongs stable optimization and sustains a higher performance plateau, consistent with its role in limiting degradation when corrective supervision becomes ineffective.

\paragraph{Teacher update strategy.}
We compare an online teacher ($\mathrm{EMA} = 0$), an EMA teacher ($\mathrm{EMA} = 0.999$), and a frozen teacher ($\mathrm{EMA} = 1$). In the frozen-teacher setting, both reflection generation and teacher velocity prediction use the frozen initialization, while the current student generates the endpoint images. As shown in Fig.~\ref{fig:training-dynamics} (b), the training curves are nearly identical across the three settings. At $\beta = 0.7$, App.~\ref{sec:teacher-win-rate} also shows similar overall declines in teacher win rate across all three update strategies, converging to comparable levels later in training. The decline persists even with a frozen teacher, showing that freezing teacher parameters alone does not preserve its relative corrective advantage. Moreover, student-generated images continue to change the shared states and privileged context even when teacher parameters are fixed, as captured by the second term of Eq.~\ref{eq:t2i-opsd-target-refresh}. We further examine correction effectiveness on fixed inputs in Section~\ref{sec:teacher-correction}.

\paragraph{Comparison with SFT.}
We compare T2I-OPSD with directly fine-tuning on teacher-refined images, using either a fixed image set (Offline SFT) or images refreshed during training (Online SFT). As shown in Fig.~\ref{fig:training-dynamics} (c), Offline SFT avoids collapse but achieves lower final performance, reflecting the limitations of fixed supervision. Online SFT refreshes its targets but becomes unstable and collapses, showing that target refresh alone is insufficient for sustained improvement. T2I-OPSD instead combines evolving teacher supervision with reference-centered velocity distillation, surpassing the performance plateau of Offline SFT while maintaining more stable training.

\begin{figure*}[t]
    \centering
    \begin{subfigure}[b]{0.33\textwidth}
        \centering
        \includegraphics[width=\linewidth]{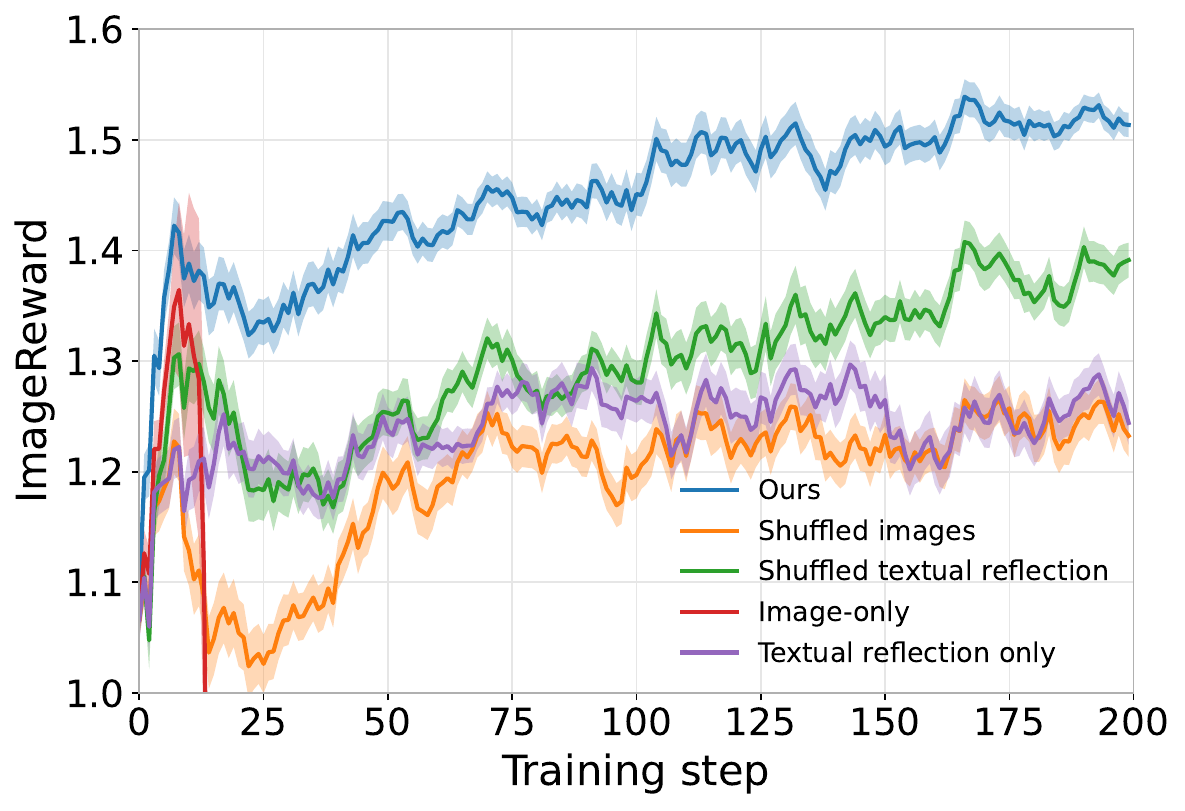}
        \caption{Teacher conditioning.}
        \label{fig:ablation-conditioning}
    \end{subfigure}\hfill
    \begin{subfigure}[b]{0.66\textwidth}
        \centering
        \includegraphics[width=\linewidth]{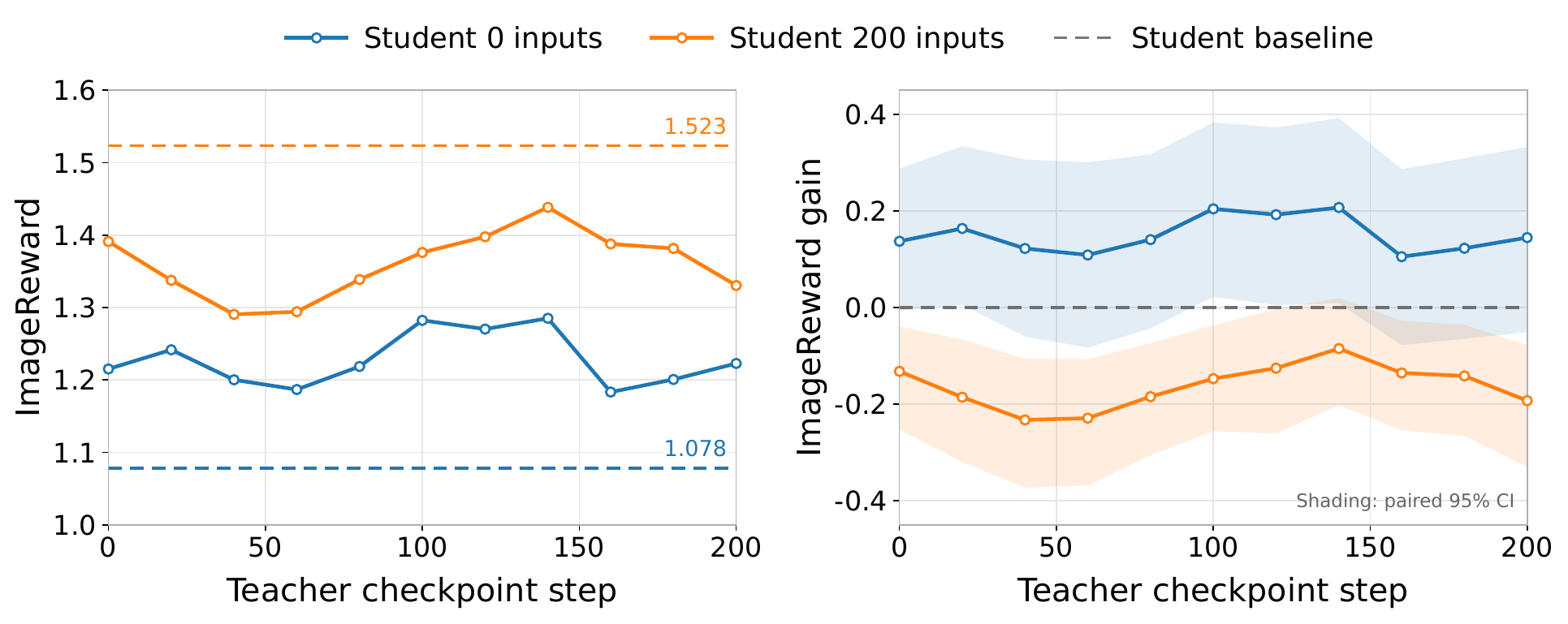}
        \caption{Correction effectiveness on fixed inputs.}
        \label{fig:teacher-correction}
    \end{subfigure}
    \caption{Teacher conditioning ablations (a) and fixed-input correction analysis (b).}
    \label{fig:reflection-analysis}
    \vspace{-4mm}
\end{figure*}

\paragraph{Teacher conditioning.}

As shown in Fig.~\ref{fig:reflection-analysis} (a), we compare
the full method with four variants: shuffled textual reflection, shuffled images, textual reflection only, and image-only.
The full method maintains a clear advantage throughout most of training
and achieves the highest final student ImageReward.
Shuffling either textual reflection or images reduces performance, highlighting the importance of correctly paired visual context and sample-specific textual reflection.
Removing the image input entirely yields stable training but lower
performance, indicating that textual conditioning alone can support
effective supervision, while visual context provides additional benefits.
In contrast, the image-only variant collapses after an initial
improvement, with gradient norms approximately five times those
of the other variants, indicating substantial optimization instability.
These observations suggest that removing textual reflection
shifts the teacher's conditioning distribution, impairing its
ability to provide stable and effective corrective supervision.
Together, these results support the complementary roles of visual
context and sample-specific textual reflection.

\subsection{Analysis of Teacher Correction}
\label{sec:teacher-correction}

To examine correction effectiveness beyond relative teacher win rates, we evaluate different teacher checkpoints on two fixed sets of prompt--image pairs generated by the initial and step-200 students. Within each set, input images, correction settings, and paired correction seeds remain fixed across teacher checkpoints. We report the corrected-image ImageReward and the paired gain over each original input, together with 95\% confidence intervals for the mean gain.

\paragraph{Results and analysis.}
As shown in Fig.~\ref{fig:teacher-correction}, teacher corrections yield positive mean gains on initial student inputs but negative mean gains on step-200 inputs, with confidence intervals below zero at most evaluated checkpoints in the latter case. Meanwhile, neither fixed input set exhibits a consistently declining corrected-image score across teacher checkpoints. These results show that the teacher retains useful correction capability on initial student outputs, yet fails to improve the stronger student's outputs on average. The diminished corrective advantage therefore reflects more than a reduced positive gain, as correction can lower the quality of later student outputs according to ImageReward. Together with the collapse observed under weak reference anchoring in Fig.~\ref{fig:training-dynamics} (a), these findings support the risk of continued reliance on ineffective corrective targets discussed in our co-drift analysis.
\section{Conclusion}
\label{sec:conclusion}

We presented T2I-OPSD, which distills reflection-conditioned supervision into prompt-only generation through velocity matching at shared student-induced states. We analyzed the risk of co-drift arising from continued reliance on ineffective corrective targets under endogenous privilege, and introduced reference-centered residual distillation to stabilize supervision. On AlphaGRPO-initialized BAGEL-7B, T2I-OPSD improves compositional alignment while preserving the original single-round inference procedure. These results demonstrate that self-reflection can improve generation through training-time supervision without additional inference-time correction.

\section{AI use statement}

We used generative AI tools to generate synthetic training prompts
as described in Section~\ref{sec:setup} and to polish the manuscript's language.
We take full responsibility for the final content of this work,
including all AI-assisted text and artifacts.

\bibliography{iclr2027_conference}
\bibliographystyle{iclr2027_conference}

\newpage
\begingroup
\makeatletter
\setlength{\@fptop}{0pt}
\setlength{\@fpsep}{12pt plus 2pt minus 2pt}
\setlength{\@fpbot}{0pt plus 1fil}
\makeatother
\appendix

\section{Implementation Details}
\label{subsec:implementation-details}

We initialize BAGEL-7B-MoT from the reflection-capable AlphaGRPO checkpoint and train it with LoRA. The student and self-teacher share the current parameters, while the reference branch retains the frozen initial SRR adapter. We train on eight A100 GPUs with one example per GPU and four gradient accumulation steps, yielding a global batch size of 32. For each generated image, we perform a 40-step rollout and use 24 timesteps for distillation. At inference, we retain only the prompt-only student, without reflection or a second round of image generation. Table~\ref{tab:hyperparameters} summarizes the full training and inference configurations.

\begin{table}[h]
\centering
\caption{Training and inference configurations of T2I-OPSD.}
\label{tab:hyperparameters}
\renewcommand{\arraystretch}{1.08}
\setlength{\tabcolsep}{8pt}
\begin{tabular}{ll}
\toprule
Setting & T2I-OPSD \\
\midrule
Backbone & BAGEL-7B-MoT \\
Initialization & AlphaGRPO checkpoint \\
Hardware & $8 \times$ A100 GPUs \\
LoRA rank & $32$ \\
LoRA alpha & $64$ \\
Optimizer & AdamW ($\beta_1=0.9$, $\beta_2=0.999$) \\
Learning rate & $1 \times 10^{-4}$ \\
Learning rate schedule & Constant \\
Weight decay & $1 \times 10^{-4}$ \\
Gradient clipping & $1.0$ (global norm) \\
Training precision & BF16 (bfloat16 autocast) \\
Training steps & $200$ \\
Global batch size & $32$ \\
Training timesteps per image & $24$ \\
Residual weight $\beta$ & $0.7$ \\
Teacher update strategy & Online (shared parameters, EMA decay $=0$) \\
Reference update strategy & Frozen (SRR adapter) \\
\midrule
Training resolution & $512 \times 512$ \\
Rollout sampling steps & $40$ \\
Rollout timestep shift & $3.0$ \\
Text CFG scale (rollout) & $4.0$ \\
Image CFG for distillation targets & Not applied \\
\midrule
Inference resolution & $1024 \times 1024$ \\
Inference sampling steps & $50$ \\
Inference text CFG scale & $4.0$ \\
Inference timestep shift & $3.0$ \\
\bottomrule
\end{tabular}
\end{table}

\section{Limitations}
\label{app:limitations}

T2I-OPSD depends strongly on the reflection capability of its initialization.
The model must already be able to identify generation errors and provide useful corrections to serve as its own teacher.
For backbones without these capabilities, reflection must be learned before distillation.
In this work, we meet this prerequisite by initializing from an AlphaGRPO checkpoint.
This dependence extends beyond the quality of reflection to the preferences it encodes.
Errors that the model recognizes and prioritizes receive corrective supervision, while those it overlooks receive little useful guidance.
The emphasis and blind spots of reflection therefore shape the capabilities that on-policy self-distillation improves.
Our substantial gains in compositional alignment, alongside more limited gains on WISE, are consistent with an initialization whose reflection focuses primarily on prompt alignment rather than world knowledge.

\section{Training Algorithm}
\label{app:training-algorithm}

The algorithm below summarizes the T2I-OPSD training procedure.
For each prompt, the current model generates an image and its reflection once, then reuses them as privileged context across $K$ sampled timesteps.
At each timestep, we add fresh noise to the generated endpoint and evaluate the student, self-teacher, and frozen reference at the resulting shared state.
The student and self-teacher share the current parameters $\theta$, while the reference retains $\theta_0$.
We interpolate the teacher and reference velocities, convert the result into an endpoint target, and optimize the prompt-only student using the self-normalized objective in Eq.~(\ref{eq:t2i-opsd-final}).
During optimization, we keep the sampled states fixed and stop gradients through the supervision targets.

\begin{algorithm}[H]
\caption{Text-to-Image On-Policy Self-Distillation (T2I-OPSD)}
\label{alg:t2i-opsd}
\small
\begin{algorithmic}[1]
\Require Reflection-capable initialization $\theta_0$, prompt dataset $\mathcal{D}$, timestep distribution $p(t)$, fixed mixing coefficient $\beta$, learning rate $\eta$, and $K$ timesteps per image.
\Statex \textbf{Initialize:} Student $\theta\leftarrow\theta_0$; keep reference $\theta_0$ frozen.
\For{each training iteration}
    \State Sample a minibatch $\mathcal{B}$ from $\mathcal{D}$ and set $\mathcal{L}\leftarrow 0$.
    \For{each prompt $c\in\mathcal{B}$}
        \State Sample $\xi\sim\mathcal{N}(0,I)$ and generate $\hat{x}_0\leftarrow\operatorname{sg}[\operatorname{Sample}_{\theta}(\xi;c)]$.
        \State Generate $r\leftarrow\mathcal{R}_{\theta}(c,\hat{x}_0)$ without gradients, with $c_S\leftarrow c$ and $c_T\leftarrow(c,\hat{x}_0,r)$.
        \State Sample $K$ timesteps $t_1,\ldots,t_K$ according to $p(t)$.
        \For{each sampled timestep $t$}
            \State Sample fresh $\epsilon\sim\mathcal{N}(0,I)$, independently of $\xi$, and set $x_t\leftarrow\operatorname{sg}[(1-t)\hat{x}_0+t\epsilon]$.
            \State Compute $v_{\mathrm{stu}}\leftarrow v_{\theta}(x_t,t\mid c_S)$.
            \State Compute $v_{\mathrm{tea}}\leftarrow\operatorname{sg}[v_{\theta}(x_t,t\mid c_T)]$ and $v_{\mathrm{anc}}\leftarrow\operatorname{sg}[v_{\theta_0}(x_t,t\mid c_S)]$.
            \State Form $v_{\mathrm{target}}\leftarrow v_{\mathrm{anc}}+\beta(v_{\mathrm{tea}}-v_{\mathrm{anc}})$.
            \State Convert to $x_{\theta}\leftarrow x_t-t v_{\mathrm{stu}}$ and $x_{\mathrm{target}}\leftarrow\operatorname{sg}[x_t-t v_{\mathrm{target}}]$.
            \State Accumulate $\displaystyle
                \mathcal{L}\leftarrow\mathcal{L}
                +\frac{1}{|\mathcal{B}|K}\,
                \frac{\|x_{\theta}-x_{\mathrm{target}}\|_2^2}
                {\operatorname{sg}[\operatorname{mean}(|x_{\theta}-x_{\mathrm{target}}|)]}$.
        \EndFor
    \EndFor
    \State Update the trainable student parameters $\theta\leftarrow\operatorname{AdamW}(\theta,\nabla_{\theta}\mathcal{L};\eta)$.
\EndFor

\Statex \textbf{Output:} Prompt-only student $v_{\theta}(x_t,t\mid c)$.
\end{algorithmic}
\end{algorithm}

\section{Motivation for Forward Resampling}
\label{subsec:forward-resampling}

AlphaGRPO trains reflective refinement with independently sampled noise. We observe that reusing the initial noise from the first generation can introduce pronounced visual artifacts during reflective refinement. As shown in Fig.~\ref{fig:srr-noise-comparison}, noise reuse produces unnatural high-frequency textures on the wall, bench, and ground, whereas fresh noise yields more natural surface textures and a different scene layout. This observation indicates that its reflective refinement capability is sensitive to noise reuse and motivates our use of independent noise to construct distillation states. Specifically, we forward-noise the current student's generated endpoint to obtain $x_t=\alpha_t\hat{x}_0+\sigma_t\epsilon$, where $\epsilon$ is independent of the initial generation noise $\xi$, rather than tying the distillation states to the original generation trajectory.

\begin{figure*}[h]
\centering
\begin{subfigure}[b]{0.33\textwidth}
\centering
\includegraphics[width=\linewidth]{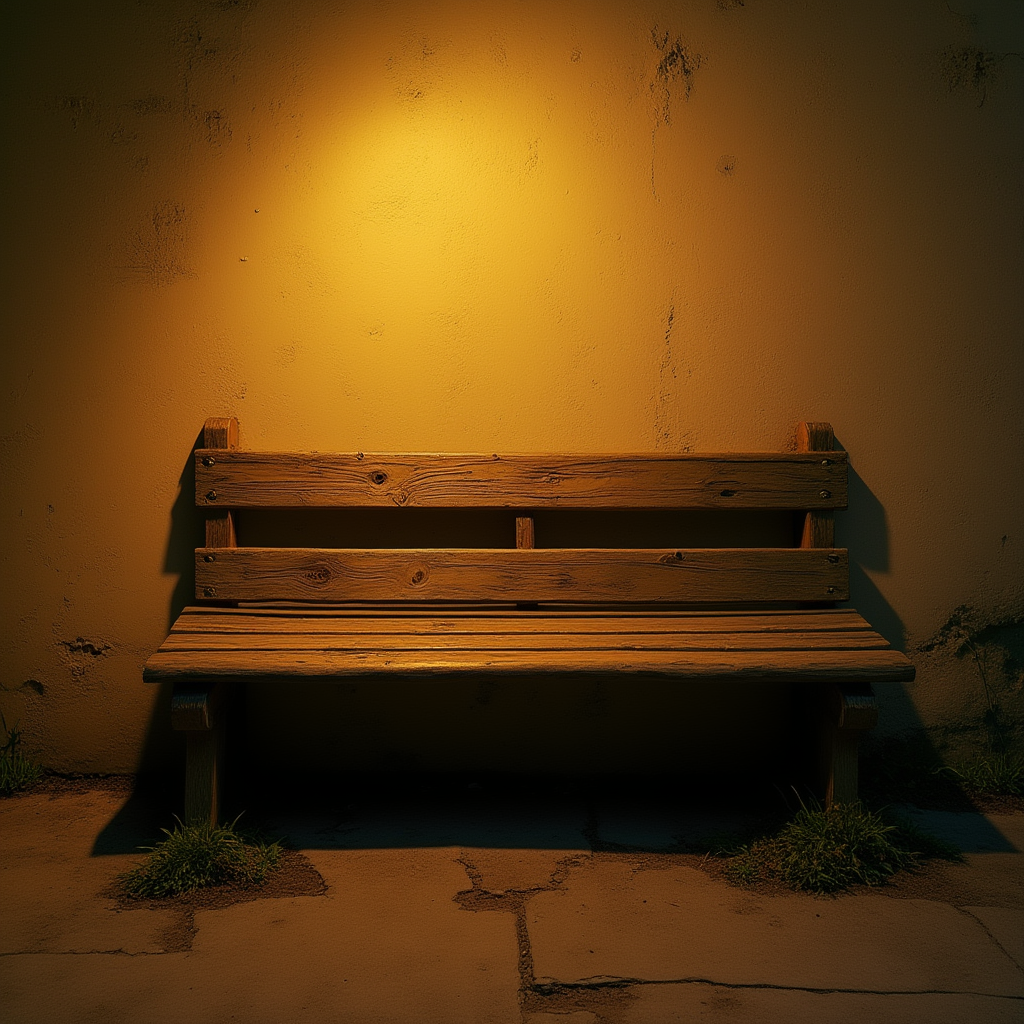}
\caption{First-turn image.}
\label{fig:srr-first-turn}
\end{subfigure}\hfill
\begin{subfigure}[b]{0.33\textwidth}
\centering
\includegraphics[width=\linewidth]{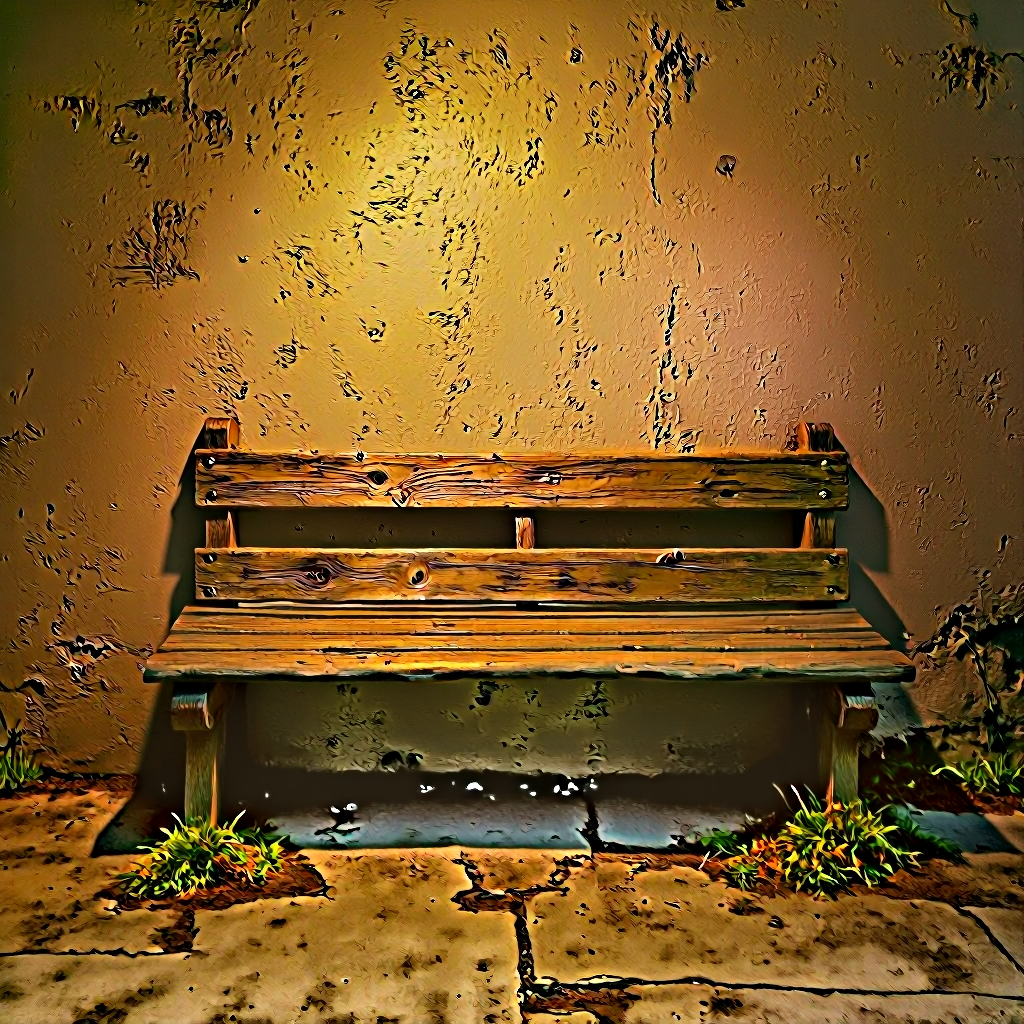}
\caption{SRR with reused noise.}
\label{fig:srr-reused-noise}
\end{subfigure}\hfill
\begin{subfigure}[b]{0.33\textwidth}
\centering
\includegraphics[width=\linewidth]{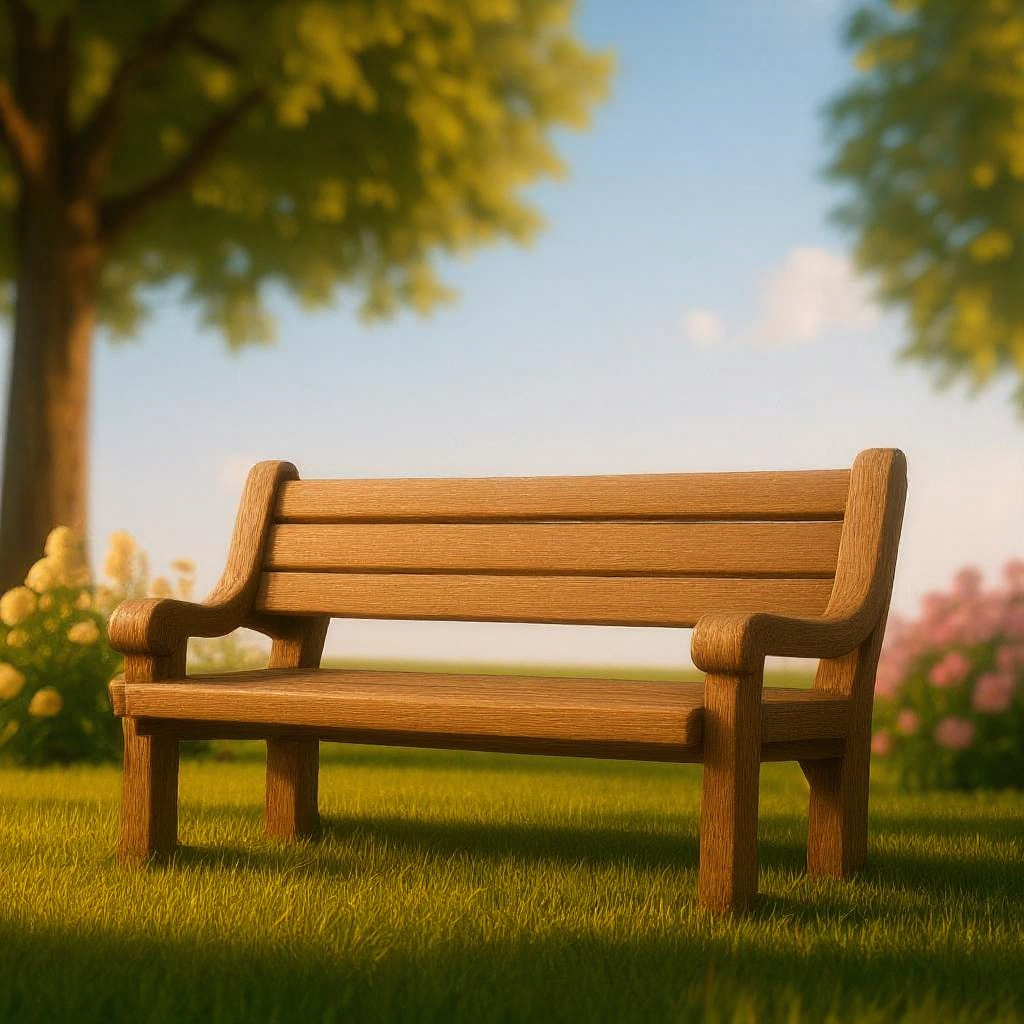}
\caption{SRR with fresh noise.}
\label{fig:srr-fresh-noise}
\end{subfigure}
\caption{\textbf{Effect of noise reuse on reflective refinement in AlphaGRPO.} (a) The first-turn image. (b) SRR with the initial noise reused from the first generation. (c) SRR with independently sampled fresh noise. Reusing the initial noise introduces pronounced texture artifacts on the wall, bench, and ground, whereas fresh noise produces more natural surface textures.}
\label{fig:srr-noise-comparison}
\end{figure*}

\section{Additional Ablation Studies}
\label{sec:additional-ablations}

\begin{figure*}[h]
    \centering
    \begin{subfigure}[b]{0.49\textwidth}
        \centering
        \includegraphics[width=\linewidth]{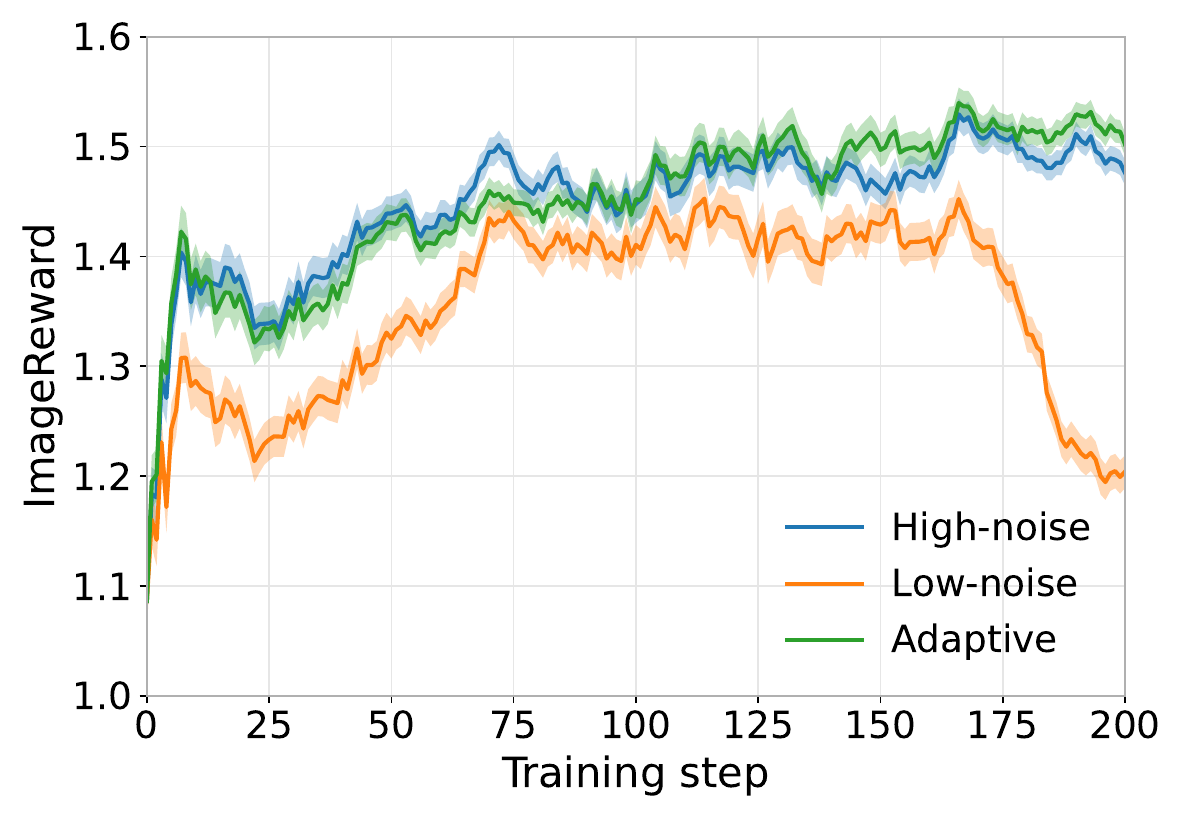}
        \caption{Timestep credit assignment.}
        \label{fig:appendix-timestep-credit}
    \end{subfigure}\hfill
    \begin{subfigure}[b]{0.49\textwidth}
        \centering
        \includegraphics[width=\linewidth]{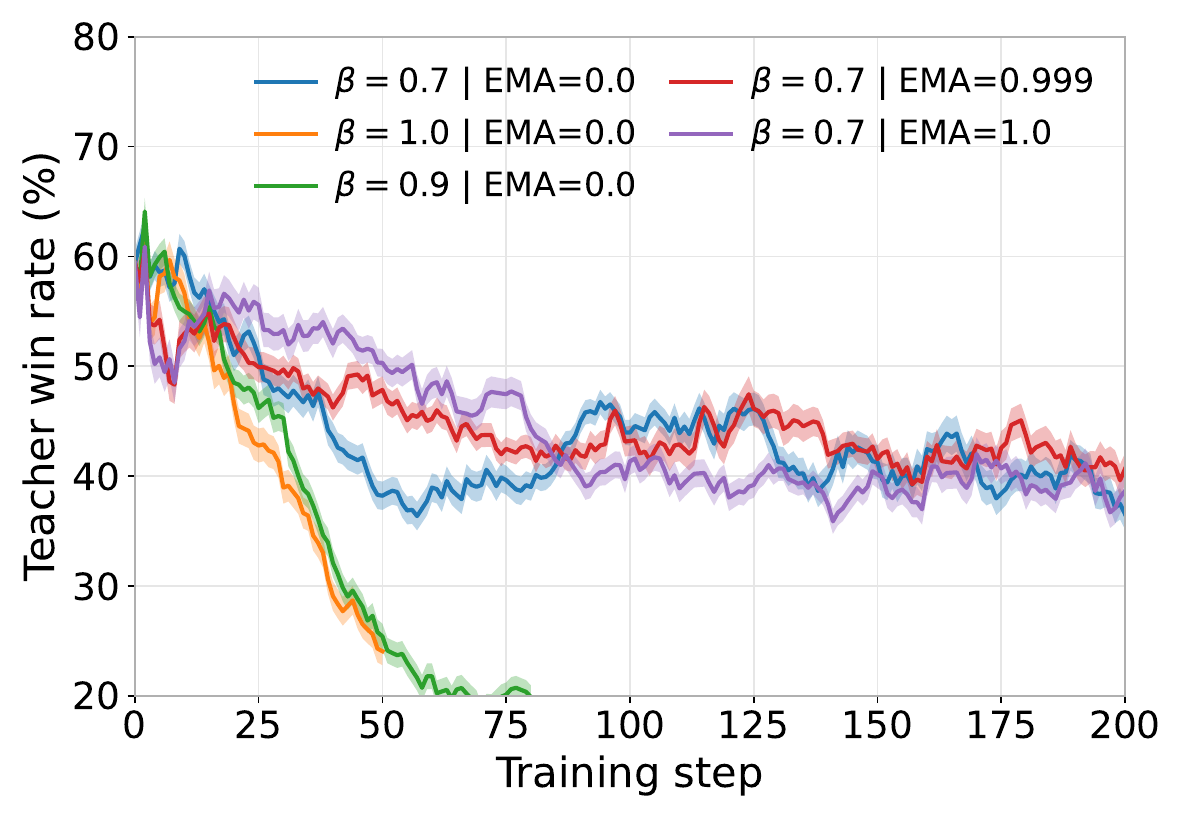}
        \caption{Teacher win rate.}
        \label{fig:appendix-teacher-win-rate}
    \end{subfigure}
    \caption{Training dynamics of timestep weighting strategies and the teacher's relative corrective advantage. (a) ImageReward curves for High-noise, Low-noise, and Adaptive. (b) Teacher win rates under different residual weights and teacher update strategies, with faint traces showing raw measurements and solid curves showing smoothed trends.}
    \label{fig:appendix-timestep-winrate}
\end{figure*}

\subsection{Timestep Credit Assignment}
\label{sec:timestep-credit-assignment}

We compare three strategies for timestep credit assignment: High-noise, Low-noise, and our Adaptive strategy. High-noise uses the noise variance $\sigma_t^2$ as a fixed weight, emphasizing high-noise states early in denoising. Low-noise uses $1-\sigma_t^2$, emphasizing low-noise states later in denoising. Here, early and late refer to the denoising stages within a generation rather than training iterations. Unlike these preset weights, Adaptive uses the self-normalized endpoint regression objective in the main text to adjust the supervision strength according to prediction errors. As shown in Fig.~\ref{fig:appendix-timestep-winrate} (a), Low-noise yields lower ImageReward scores throughout most of training and degrades sharply at later training steps. High-noise and Adaptive follow similar overall trends, but Adaptive generally maintains slightly higher scores toward the end of training. These results support adaptive timestep weighting rather than a fixed emphasis on a particular denoising stage.

\subsection{Teacher Win Rate Analysis}
\label{sec:teacher-win-rate}

\paragraph{Evaluation protocol.}
We use teacher win rate to measure the relative corrective advantage of reflection conditioning over prompt-only conditioning. After obtaining the current student's first-turn image and its textual reflection, we independently sample fresh noise and use the same noise for both the prompt-only student branch and the teacher branch conditioned on the image and reflection. Teacher win rate is the fraction of pairs in which the teacher image receives a strictly higher ImageReward score than the student image. The comparison uses the newly generated student image rather than the first-turn image supplied as teacher context. This metric is used only for monitoring and analysis and does not affect training.

\paragraph{Training dynamics.}
As shown in Fig.~\ref{fig:appendix-timestep-winrate} (b), teacher win rates generally decline over training, indicating that reflective corrections become less advantageous relative to the student. With $\beta=0.9$ or $1.0$, win rates fall more rapidly at early training steps, consistent with the training degradation under weak anchoring reported in the main text. In contrast, $\beta=0.7$ slows this decline and retains higher teacher win rates during subsequent training, indicating a more sustained relative corrective advantage under moderate reference anchoring.

At $\beta=0.7$, online, EMA, and frozen teachers all exhibit declining win rates and reach comparable levels later in training. The decline persists even when teacher parameters are fixed, showing that freezing parameters alone is insufficient to preserve the teacher's relative corrective advantage. Student-generated images continue to refresh the supervised states and privileged context, so fixed parameters do not eliminate the cross-step feedback between the student and its supervision. However, declining win rates alone cannot distinguish changes in teacher correction effectiveness from improvements in the student. Section~\ref{sec:teacher-correction} therefore complements this analysis by evaluating absolute correction scores and paired gains on fixed student inputs.

\section{Validation on an Additional Backbone}
\label{sec:sana-transfer}

\paragraph{Experimental setup.}
To examine the applicability of T2I-OPSD beyond BAGEL, we adapt it to SANA~\citep{xie2024sana} using a Reflect-DiT~\citep{li2025reflect} checkpoint with reflection-conditioned generation capability as initialization. We use the same training dataset as in our BAGEL experiments, generating images at $1024 \times 1024$ resolution with 20 sampling steps and a CFG scale of 4.5. We optimize LoRA adapters in the denoising backbone with rank and alpha both set to 32, using a constant learning rate of $10^{-4}$. Training is performed on eight NVIDIA H20 GPUs with four gradient accumulation steps and a nominal batch size of 32, requiring approximately 42.9 H20 GPU-hours for 200 steps.

\paragraph{Training dynamics.}
As shown in Fig.~\ref{fig:sana-transfer}, the student's ImageReward increases overall during the first 200 training steps despite intermediate fluctuations, supporting the applicability of our distillation approach beyond BAGEL. The resulting student retains prompt-only generation, requiring neither reflection nor iterative correction at inference time.

\begin{figure}[t]
    \centering
    \includegraphics[width=0.6\linewidth]
    {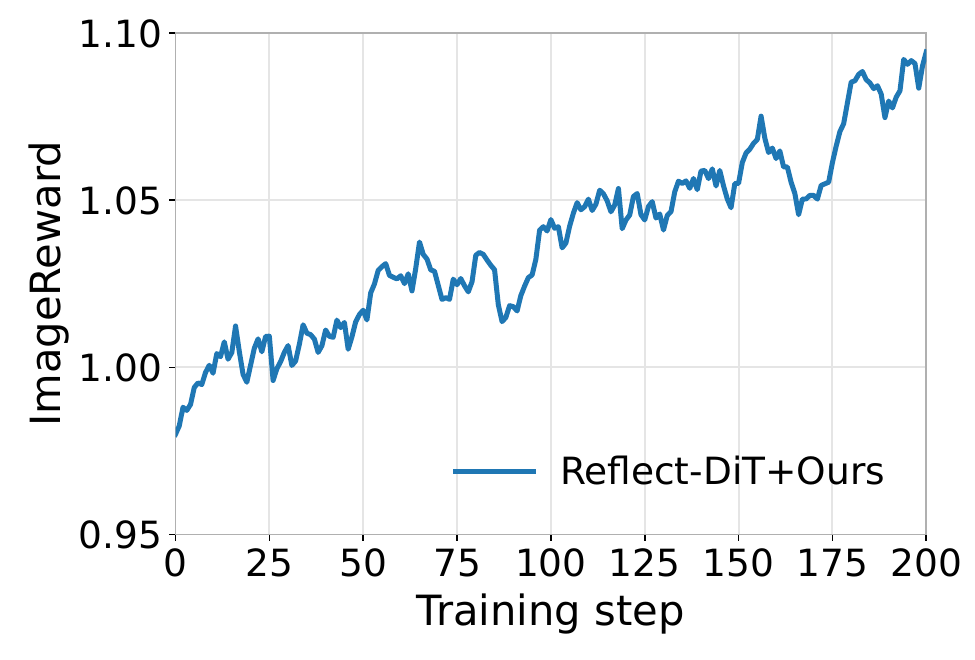}
    \caption{
    Student ImageReward during the first 200 training steps
    in the SANA/Reflect-DiT setting.
    }
    \label{fig:sana-transfer}
\end{figure}

\subsection{Training-Cost Comparison}
\label{sec:training-cost}

\paragraph{Comparison setup.}
We focus the training-time comparison on T2I-OPSD and Self-SpectraReward, both of which perform online post-training. UniCorn, SRUM, and BAGEL-RecA use offline post-training and are included in the benchmark comparison but not in this timing analysis. Among the additional BAGEL-based baselines, Self-SpectraReward achieves the highest scores on TIIF-Bench, DPG-Bench, and GenEval in our evaluation. Both online methods are timed on eight NVIDIA H20 GPUs. T2I-OPSD requires 14.40 hours, compared with 58.27 hours for Self-SpectraReward, corresponding to 115.20 and 466.16 H20 GPU-hours, respectively.

\begin{figure}[t]
    \centering
    \begin{subfigure}[b]{0.48\linewidth}
        \centering
        \includegraphics[width=\linewidth]{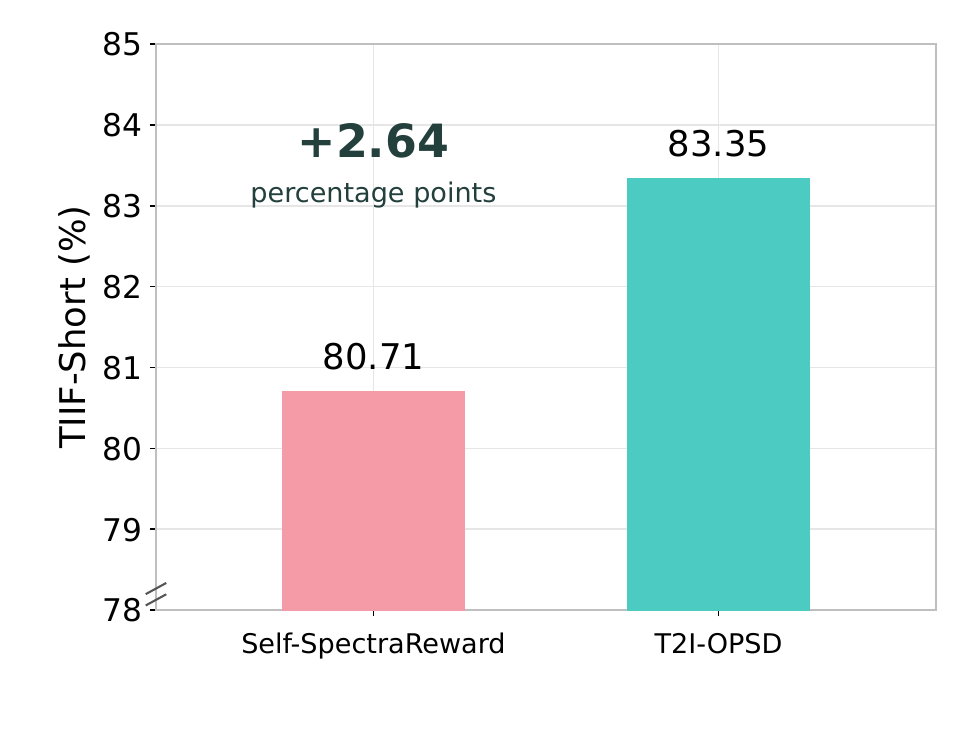}
        \caption{TIIF-Bench short prompts.}
        \label{fig:cost-tiif}
    \end{subfigure}\hfill
    \begin{subfigure}[b]{0.48\linewidth}
        \centering
        \includegraphics[width=\linewidth]{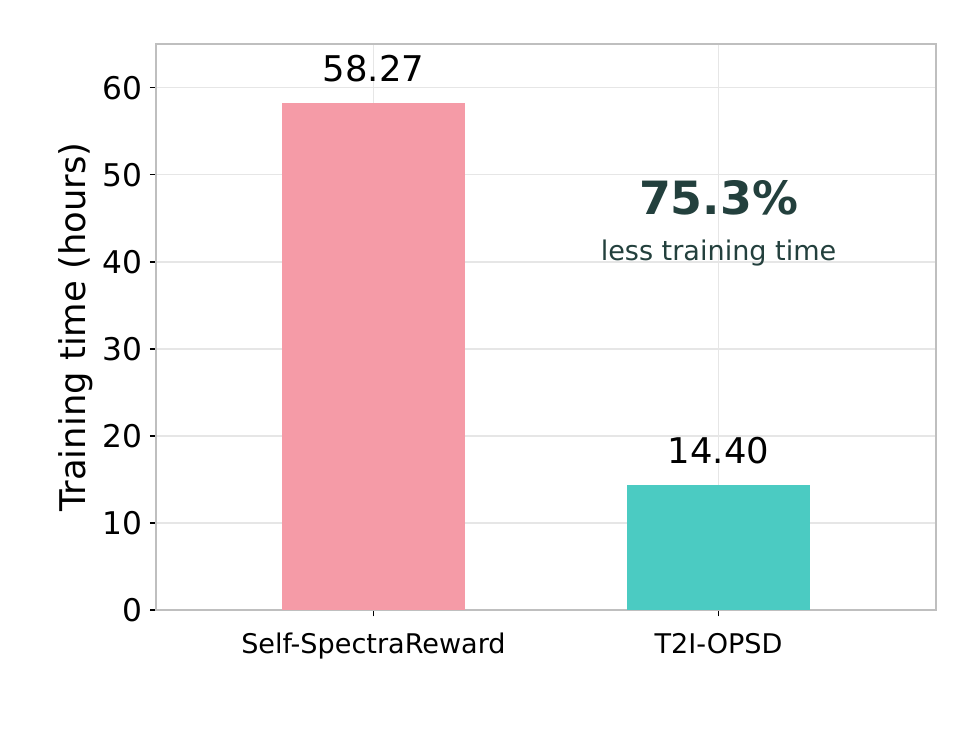}
        \caption{Training time on eight H20 GPUs.}
        \label{fig:cost-time}
    \end{subfigure}
    \caption{Performance and training-time comparison with Self-SpectraReward.}
    \label{fig:training-cost}
\end{figure}

\paragraph{Results and analysis.}
As reported in Table~\ref{tab:main-results}, both online methods outperform UniCorn, SRUM, and BAGEL-RecA on GenEval, DPG-Bench, and both TIIF-Bench prompt settings under our evaluation protocol. T2I-OPSD further improves upon Self-SpectraReward while requiring substantially less training time. Specifically, Fig.~\ref{fig:training-cost} shows a TIIF-Bench short-prompt score of 83.35 versus 80.71, an improvement of 2.64 percentage points, together with a 75.3\% reduction in training time. These results demonstrate higher generation performance with lower training cost than the compared online baseline under the respective training configurations.

\section{User Study}
\label{sec:user-study}

Fig.~\ref{fig:user-study-interface} shows the interface used in our user study. For each prompt, participants view four images generated by BAGEL, AlphaGRPO, AlphaGRPO+SRR, and T2I-OPSD. We display the prompt above the images and randomly assign the four methods to positions A--D without revealing their identities. Participants select the image they prefer, prioritizing alignment with the prompt while also considering aesthetic quality. They can enlarge each image to inspect its details before making a choice.

\begin{figure}[t]
    \centering
    \includegraphics[width=0.78\linewidth]{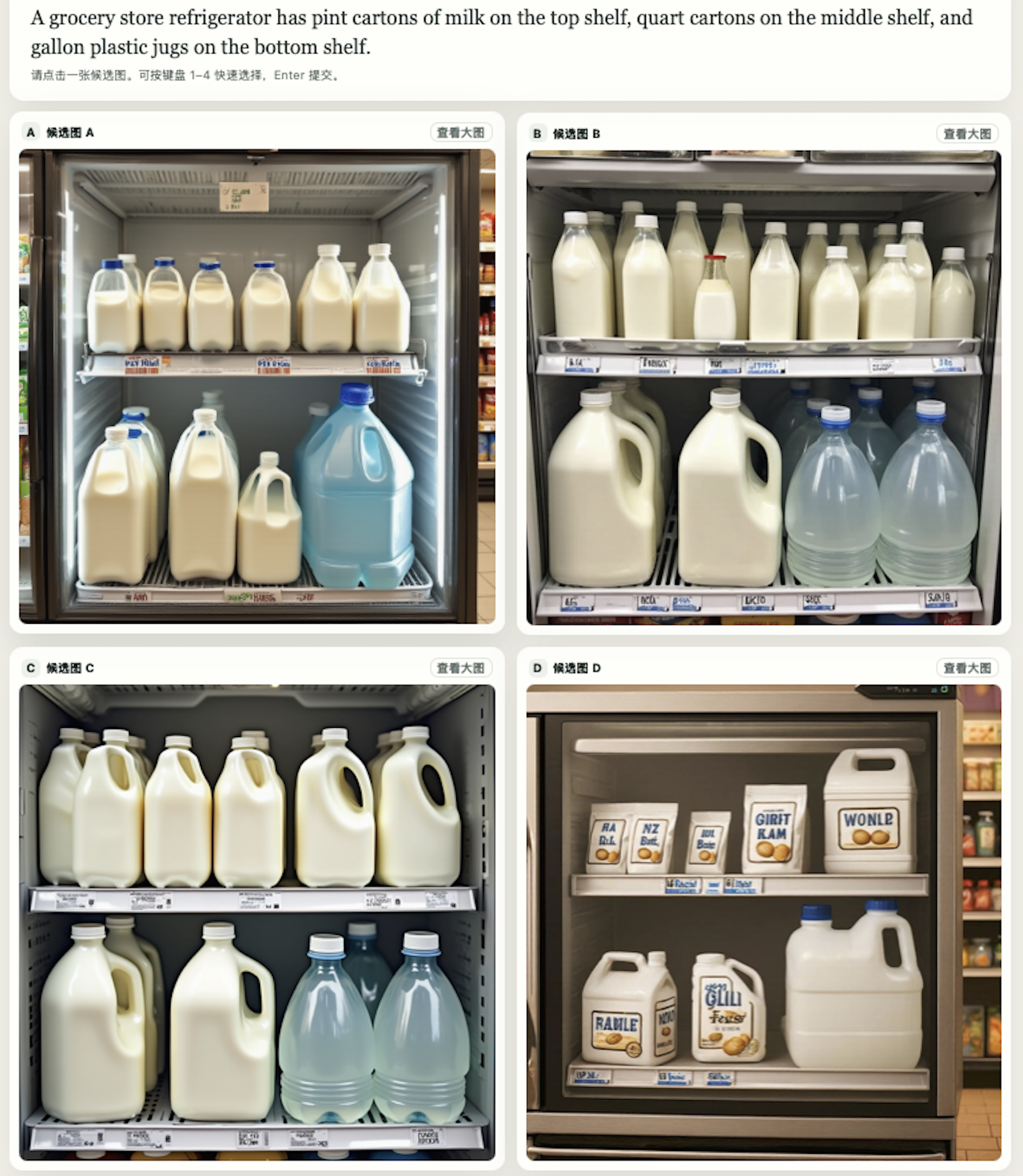}
    \caption{\textbf{User study interface.} The prompt appears above four anonymous images arranged in random order. Participants select their preferred image based primarily on prompt alignment, while also considering aesthetic quality.}
    \label{fig:user-study-interface}
\end{figure}

\section{More visualization}
\label{sec:appendix-visualization}

\paragraph{Additional qualitative analysis.}
Fig.~\ref{fig:appendix-visualization} compares BAGEL, AlphaGRPO, AlphaGRPO with SRR, and T2I-OPSD on compositional prompts. In the first row, our method preserves both the brown bed and the pink cell phone; in the second row, it places the knife to the right of the suitcase, matching the requested spatial relation. The last row further illustrates its ability to combine metallic toiletries with a pink grapefruit half on a patterned plate. These examples complement the quantitative results by illustrating attribute binding and spatial alignment in single-round generation, without inference-time refinement.

\section{Additional benchmark results}
\label{sec:appendix-benchmark}

\paragraph{Additional quantitative analysis.}
The detailed results highlight the compositional gains of T2I-OPSD. On GenEval (Table~\ref{tab:appendix-geneval}), our method achieves the highest overall score among the compared UMMs (85.04) and a color-attribution score of 82.00, exceeding AlphaGRPO with SRR by 17.00 points. On DPG-Bench (Table~\ref{tab:appendix-dpg}), it attains the best entity and attribute scores among the compared UMMs (92.75 and 93.16), with an overall score of 88.77. On TIIF-Bench (Tables~\ref{tab:appendix-tiif-short-basic}--\ref{tab:appendix-tiif-long-advanced}), it leads the compared UMMs in text generation (78.28/77.38 for short/long prompts) and real-world following (89.93/87.31), without inference-time refinement. For SD3, FLUX.1-dev, Show-o, and Janus-Pro, the appendix reports published TIIF-Bench testmini results evaluated with GPT-4o~\citep{gpt4o}, whereas Table~\ref{tab:main-results} uses the corresponding Qwen2.5-VL-72B-evaluated results. Both sets of external baseline scores are taken from TIIF-Bench~\citep{tiif}, and the different evaluators account for their differing reported values. On WISE (Table~\ref{tab:appendix-wise}), its overall score improves from 0.38/0.39 for BAGEL/AlphaGRPO to 0.41. Our method primarily targets text--image alignment and does not introduce additional world knowledge. The modest WISE improvement is consistent with this focus, while a gap to stronger models on knowledge-intensive generation remains.

\clearpage
\begin{figure}[!htbp]
    \centering
    \includegraphics[width=\linewidth]{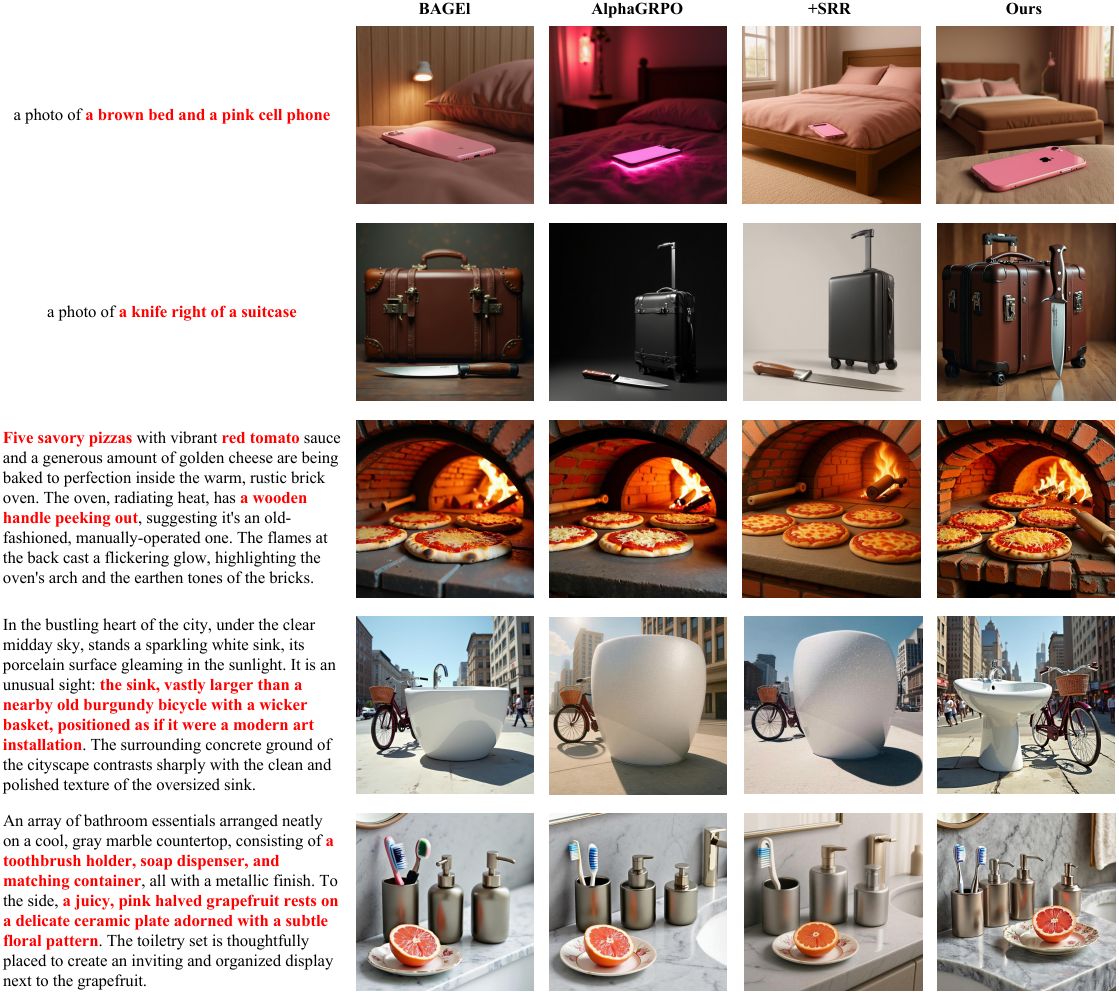}
    \caption{Additional qualitative comparisons for text-to-image generation. Each row shows a prompt and the results of BAGEL, AlphaGRPO, AlphaGRPO with SRR, and our method, from left to right. Red text highlights selected requirements in the prompts.}
    \label{fig:appendix-visualization}
\end{figure}
\clearpage

\begin{table}[!htbp]
\centering
\caption{GenEval results (\%). $\dagger$ denotes an LLM prompt rewriter. All metrics are higher-is-better; -- indicates unavailable results. \textbf{Bold} indicates the best among UMMs. ``$*$'' marks results reproduced by us, including the + SRR variant under AlphaGRPO. ``+ SRR'' denotes inference-time self-reflective refinement.}
\label{tab:appendix-geneval}
\footnotesize
\setlength{\tabcolsep}{3pt}
\renewcommand{\arraystretch}{1.12}
\begin{tabular*}{\linewidth}{@{\extracolsep{\fill}}lccccccc@{}}
\toprule
Model & Single & Two & Count & Colors & Position & Color attr. & Overall \\
\midrule
\midrule
\multicolumn{8}{l}{\textit{Generation-Only Models}} \\
\parbox[t]{0.39\linewidth}{\raggedright PixArt-$\alpha$~\citep{pixart_alpha}} & 98.00 & 50.00 & 44.00 & 80.00 & 8.00 & 7.00 & 48.00 \\
\parbox[t]{0.39\linewidth}{\raggedright Emu3-Gen~\citep{emu3}} & 98.00 & 71.00 & 34.00 & 81.00 & 17.00 & 21.00 & 54.00 \\
\parbox[t]{0.39\linewidth}{\raggedright SDXL~\citep{sdxl}} & 98.00 & 74.00 & 39.00 & 85.00 & 15.00 & 23.00 & 55.00 \\
\parbox[t]{0.39\linewidth}{\raggedright DALL-E 3~\citep{dalle3}} & 96.00 & 87.00 & 47.00 & 83.00 & 43.00 & 45.00 & 67.00 \\
\parbox[t]{0.39\linewidth}{\raggedright SD3-Medium~\citep{sd3}} & 99.00 & 94.00 & 72.00 & 89.00 & 33.00 & 60.00 & 74.00 \\
\parbox[t]{0.39\linewidth}{\raggedright FLUX.1-dev$^{\dagger}$~\citep{flux}} & 98.00 & 93.00 & 75.00 & 93.00 & 68.00 & 65.00 & 82.00 \\
\midrule
\multicolumn{8}{l}{\textit{Unified Multimodal Models}} \\
\parbox[t]{0.39\linewidth}{\raggedright SEED-X~\citep{seedx}} & 97.00 & 58.00 & 26.00 & 80.00 & 19.00 & 14.00 & 49.00 \\
\parbox[t]{0.39\linewidth}{\raggedright TokenFlow-XL~\citep{tokenflow}} & 95.00 & 60.00 & 41.00 & 81.00 & 16.00 & 24.00 & 55.00 \\
\parbox[t]{0.39\linewidth}{\raggedright ILLUME~\citep{illume}} & 99.00 & 86.00 & 45.00 & 71.00 & 39.00 & 28.00 & 61.00 \\
\parbox[t]{0.39\linewidth}{\raggedright Transfusion~\citep{transfusion}} & -- & -- & -- & -- & -- & -- & 63.00 \\
\parbox[t]{0.39\linewidth}{\raggedright Emu3-Gen$^{\dagger}$~\citep{emu3}} & 99.00 & 81.00 & 42.00 & 80.00 & 49.00 & 45.00 & 66.00 \\
\parbox[t]{0.39\linewidth}{\raggedright Show-o~\citep{showo}} & 98.00 & 80.00 & 66.00 & 84.00 & 31.00 & 50.00 & 68.00 \\
\parbox[t]{0.39\linewidth}{\raggedright Janus-Pro-7B~\citep{janus}} & 99.00 & 89.00 & 59.00 & 90.00 & \textbf{79.00} & 66.00 & 80.00 \\
\parbox[t]{0.39\linewidth}{\raggedright MetaQuery-XL$^{\dagger}$~\citep{metaqueries}} & -- & -- & -- & -- & -- & -- & 80.00 \\
\parbox[t]{0.39\linewidth}{\raggedright BAGEL$^{*}$~\citep{bagel}} & \textbf{100.00} & \textbf{97.98} & 73.75 & 81.91 & 50.00 & 57.00 & 76.77 \\
\parbox[t]{0.39\linewidth}{\raggedright AlphaGRPO$^{*}$~\citep{alphagrpo}} & \textbf{100.00} & 89.90 & \textbf{80.00} & 85.11 & 54.00 & 54.00 & 77.17 \\
\parbox[t]{0.39\linewidth}{\raggedright \quad + SRR~\citep{alphagrpo}} & 98.75 & 92.93 & 72.50 & 89.36 & 59.00 & 65.00 & 79.59 \\
\parbox[t]{0.39\linewidth}{\raggedright \textbf{Ours}$^{*}$} & \textbf{100.00} & \textbf{97.98} & 78.75 & \textbf{91.49} & 60.00 & \textbf{82.00} & \textbf{85.04} \\
\bottomrule
\end{tabular*}
\end{table}

\begin{table}[!htbp]
\centering
\caption{TIIF-Bench with short prompts: overall, basic following, and real-world results (\%). All metrics are higher-is-better. \textbf{Bold} indicates the best among UMMs. ``$*$'' marks results reproduced by us, including the + SRR variant under AlphaGRPO. ``+ SRR'' denotes inference-time self-reflective refinement.}
\label{tab:appendix-tiif-short-basic}
\footnotesize
\setlength{\tabcolsep}{3pt}
\renewcommand{\arraystretch}{1.12}
\begin{tabular*}{\linewidth}{@{\extracolsep{\fill}}lcccccc@{}}
\toprule
Model & Overall & Basic avg. & Attribute & Relation & Reasoning & Real world \\
\midrule
\midrule
\multicolumn{7}{l}{\textit{Generation-Only Models}} \\
\parbox[t]{0.39\linewidth}{\raggedright FLUX.1 dev~\citep{flux}} & 71.09 & 83.12 & 87.05 & 87.25 & 75.01 & 70.72 \\
\parbox[t]{0.39\linewidth}{\raggedright SD XL~\citep{sdxl}} & 54.96 & 65.72 & 59.33 & 77.57 & 60.32 & 50.92 \\
\parbox[t]{0.39\linewidth}{\raggedright SD 3~\citep{sd3}} & 67.46 & 78.32 & 83.33 & 82.07 & 71.07 & 63.23 \\
\parbox[t]{0.39\linewidth}{\raggedright SD 3.5 L~\citep{sd35}} & 71.15 & 78.34 & 79.50 & 80.96 & 72.46 & 64.43 \\
\parbox[t]{0.39\linewidth}{\raggedright Llamagen~\citep{sun2024autoregressive}} & 41.67 & 53.00 & 48.33 & 59.57 & 51.07 & 39.73 \\
\parbox[t]{0.39\linewidth}{\raggedright Infinity~\citep{Infinity}} & 62.07 & 73.08 & 74.33 & 72.82 & 72.07 & 54.28 \\
\midrule
\multicolumn{7}{l}{\textit{Unified Multimodal Models}} \\
\parbox[t]{0.39\linewidth}{\raggedright Show-o~\citep{showo}} & 59.72 & 73.08 & 74.83 & 78.82 & 65.57 & 55.02 \\
\parbox[t]{0.39\linewidth}{\raggedright JanusPro~\citep{janus}} & 66.50 & 79.33 & 79.33 & 78.32 & 80.32 & 65.84 \\
\parbox[t]{0.39\linewidth}{\raggedright BAGEL$^{*}$~\citep{bagel}} & 74.66 & 83.49 & 83.50 & 88.70 & 78.25 & 76.49 \\
\parbox[t]{0.39\linewidth}{\raggedright AlphaGRPO$^{*}$~\citep{alphagrpo}} & 76.96 & 83.77 & 83.00 & 87.02 & 81.29 & 78.73 \\
\parbox[t]{0.39\linewidth}{\raggedright \quad + SRR~\citep{alphagrpo}} & 77.60 & \textbf{88.46} & 89.00 & 87.26 & \textbf{89.10} & 76.12 \\
\parbox[t]{0.39\linewidth}{\raggedright \textbf{Ours}$^{*}$} & \textbf{83.35} & 87.83 & \textbf{92.50} & \textbf{91.13} & 79.85 & \textbf{89.93} \\
\bottomrule
\end{tabular*}
\end{table}

\begin{table}[!htbp]
\centering
\caption{TIIF-Bench with short prompts: advanced following results (\%). All metrics are higher-is-better. \textbf{Bold} indicates the best among UMMs. Attr., Rel., and Reas. denote attribute, relation, and reasoning. ``$*$'' marks results reproduced by us, including the + SRR variant under AlphaGRPO. ``+ SRR'' denotes inference-time self-reflective refinement.}
\label{tab:appendix-tiif-short-advanced}
\footnotesize
\setlength{\tabcolsep}{3pt}
\renewcommand{\arraystretch}{1.12}
\begin{tabular*}{\linewidth}{@{\extracolsep{\fill}}lcccccc@{}}
\toprule
Model & Adv. avg. & Attr.+Rel. & Attr.+Reas. & Rel.+Reas. & Style & Text \\
\midrule
\midrule
\multicolumn{7}{l}{\textit{Generation-Only Models}} \\
\parbox[t]{0.39\linewidth}{\raggedright FLUX.1 dev~\citep{flux}} & 65.79 & 67.07 & 73.84 & 69.09 & 66.67 & 43.83 \\
\parbox[t]{0.39\linewidth}{\raggedright SD XL~\citep{sdxl}} & 49.73 & 47.82 & 56.22 & 52.59 & 73.33 & 16.83 \\
\parbox[t]{0.39\linewidth}{\raggedright SD 3~\citep{sd3}} & 61.46 & 61.07 & 68.84 & 50.96 & 66.67 & 59.83 \\
\parbox[t]{0.39\linewidth}{\raggedright SD 3.5 L~\citep{sd35}} & 67.67 & 66.46 & 73.53 & 60.03 & 73.33 & 70.52 \\
\parbox[t]{0.39\linewidth}{\raggedright Llamagen~\citep{sun2024autoregressive}} & 35.89 & 38.82 & 40.84 & 49.59 & 46.67 & 0.00 \\
\parbox[t]{0.39\linewidth}{\raggedright Infinity~\citep{Infinity}} & 56.64 & 60.44 & 74.22 & 60.22 & 80.00 & 10.83 \\
\midrule
\multicolumn{7}{l}{\textit{Unified Multimodal Models}} \\
\parbox[t]{0.39\linewidth}{\raggedright Show-o~\citep{showo}} & 53.67 & 60.95 & 68.59 & 66.46 & 63.33 & 3.83 \\
\parbox[t]{0.39\linewidth}{\raggedright JanusPro~\citep{janus}} & 59.71 & 66.07 & 70.46 & 67.22 & 60.00 & 28.83 \\
\parbox[t]{0.39\linewidth}{\raggedright BAGEL$^{*}$~\citep{bagel}} & 72.51 & 77.11 & 67.23 & 75.72 & 73.33 & 51.58 \\
\parbox[t]{0.39\linewidth}{\raggedright AlphaGRPO$^{*}$~\citep{alphagrpo}} & 75.93 & 83.20 & 72.13 & 74.91 & 76.67 & 55.66 \\
\parbox[t]{0.39\linewidth}{\raggedright \quad + SRR~\citep{alphagrpo}} & \textbf{81.19} & 85.55 & \textbf{83.81} & \textbf{81.24} & \textbf{90.00} & 16.29 \\
\parbox[t]{0.39\linewidth}{\raggedright \textbf{Ours}$^{*}$} & 79.46 & \textbf{85.63} & 79.02 & 73.83 & 80.00 & \textbf{78.28} \\
\bottomrule
\end{tabular*}
\end{table}

\begin{table}[!htbp]
\centering
\caption{TIIF-Bench with long prompts: overall, basic following, and real-world results (\%). All metrics are higher-is-better. \textbf{Bold} indicates the best among UMMs. ``$*$'' marks results reproduced by us, including the + SRR variant under AlphaGRPO. ``+ SRR'' denotes inference-time self-reflective refinement.}
\label{tab:appendix-tiif-long-basic}
\footnotesize
\setlength{\tabcolsep}{3pt}
\renewcommand{\arraystretch}{1.12}
\begin{tabular*}{\linewidth}{@{\extracolsep{\fill}}lcccccc@{}}
\toprule
Model & Overall & Basic avg. & Attribute & Relation & Reasoning & Real world \\
\midrule
\midrule
\multicolumn{7}{l}{\textit{Generation-Only Models}} \\
\parbox[t]{0.39\linewidth}{\raggedright FLUX.1 dev~\citep{flux}} & 71.78 & 78.65 & 83.17 & 80.39 & 72.39 & 71.47 \\
\parbox[t]{0.39\linewidth}{\raggedright SD XL~\citep{sdxl}} & 42.13 & 53.28 & 50.83 & 62.57 & 46.57 & 41.59 \\
\parbox[t]{0.39\linewidth}{\raggedright SD 3~\citep{sd3}} & 66.09 & 77.75 & 79.83 & 78.82 & 74.07 & 67.34 \\
\parbox[t]{0.39\linewidth}{\raggedright SD 3.5 L~\citep{sd35}} & 66.96 & 79.56 & 76.50 & 83.21 & 78.71 & 66.39 \\
\parbox[t]{0.39\linewidth}{\raggedright Llamagen~\citep{sun2024autoregressive}} & 38.22 & 50.00 & 42.33 & 60.32 & 47.32 & 35.62 \\
\parbox[t]{0.39\linewidth}{\raggedright Infinity~\citep{Infinity}} & 62.32 & 75.41 & 76.83 & 77.57 & 71.82 & 56.89 \\
\midrule
\multicolumn{7}{l}{\textit{Unified Multimodal Models}} \\
\parbox[t]{0.39\linewidth}{\raggedright Show-o~\citep{showo}} & 58.86 & 75.83 & 79.83 & 78.32 & 69.32 & 50.92 \\
\parbox[t]{0.39\linewidth}{\raggedright JanusPro~\citep{janus}} & 65.02 & 78.25 & 82.33 & 73.32 & 79.07 & 60.25 \\
\parbox[t]{0.39\linewidth}{\raggedright BAGEL$^{*}$~\citep{bagel}} & 75.42 & 81.40 & 82.50 & 83.44 & 78.25 & 77.24 \\
\parbox[t]{0.39\linewidth}{\raggedright AlphaGRPO$^{*}$~\citep{alphagrpo}} & 78.19 & 83.55 & 88.00 & 86.91 & 75.73 & 80.60 \\
\parbox[t]{0.39\linewidth}{\raggedright \quad + SRR~\citep{alphagrpo}} & 78.06 & \textbf{86.47} & 87.00 & 85.92 & \textbf{86.50} & 71.64 \\
\parbox[t]{0.39\linewidth}{\raggedright \textbf{Ours}$^{*}$} & \textbf{83.28} & 85.96 & \textbf{88.50} & \textbf{88.01} & 81.38 & \textbf{87.31} \\
\bottomrule
\end{tabular*}
\end{table}

\begin{table}[!htbp]
\centering
\caption{TIIF-Bench with long prompts: advanced following results (\%). All metrics are higher-is-better. \textbf{Bold} indicates the best among UMMs. Attr., Rel., and Reas. denote attribute, relation, and reasoning. ``$*$'' marks results reproduced by us, including the + SRR variant under AlphaGRPO. ``+ SRR'' denotes inference-time self-reflective refinement.}
\label{tab:appendix-tiif-long-advanced}
\footnotesize
\setlength{\tabcolsep}{3pt}
\renewcommand{\arraystretch}{1.12}
\begin{tabular*}{\linewidth}{@{\extracolsep{\fill}}lcccccc@{}}
\toprule
Model & Adv. avg. & Attr.+Rel. & Attr.+Reas. & Rel.+Reas. & Style & Text \\
\midrule
\midrule
\multicolumn{7}{l}{\textit{Generation-Only Models}} \\
\parbox[t]{0.39\linewidth}{\raggedright FLUX.1 dev~\citep{flux}} & 68.54 & 73.69 & 73.34 & 71.59 & 66.67 & 52.83 \\
\parbox[t]{0.39\linewidth}{\raggedright SD XL~\citep{sdxl}} & 36.22 & 35.57 & 45.34 & 36.09 & 60.00 & 0.83 \\
\parbox[t]{0.39\linewidth}{\raggedright SD 3~\citep{sd3}} & 59.56 & 64.07 & 70.34 & 57.84 & 76.67 & 20.83 \\
\parbox[t]{0.39\linewidth}{\raggedright SD 3.5 L~\citep{sd35}} & 61.18 & 61.89 & 74.15 & 61.53 & 63.33 & 42.52 \\
\parbox[t]{0.39\linewidth}{\raggedright Llamagen~\citep{sun2024autoregressive}} & 32.61 & 31.57 & 47.22 & 46.22 & 33.33 & 0.00 \\
\parbox[t]{0.39\linewidth}{\raggedright Infinity~\citep{Infinity}} & 54.98 & 55.57 & 64.71 & 59.71 & 73.33 & 23.83 \\
\midrule
\multicolumn{7}{l}{\textit{Unified Multimodal Models}} \\
\parbox[t]{0.39\linewidth}{\raggedright Show-o~\citep{showo}} & 50.38 & 56.82 & 68.96 & 56.22 & 66.67 & 2.83 \\
\parbox[t]{0.39\linewidth}{\raggedright JanusPro~\citep{janus}} & 58.82 & 56.20 & 70.84 & 59.97 & 70.00 & 33.83 \\
\parbox[t]{0.39\linewidth}{\raggedright BAGEL$^{*}$~\citep{bagel}} & 75.31 & 81.06 & 76.05 & 71.56 & 66.67 & 61.99 \\
\parbox[t]{0.39\linewidth}{\raggedright AlphaGRPO$^{*}$~\citep{alphagrpo}} & 79.23 & 82.45 & 78.70 & 79.91 & 76.67 & 54.75 \\
\parbox[t]{0.39\linewidth}{\raggedright \quad + SRR~\citep{alphagrpo}} & 79.81 & 82.26 & 80.22 & 80.89 & \textbf{83.33} & 44.80 \\
\parbox[t]{0.39\linewidth}{\raggedright \textbf{Ours}$^{*}$} & \textbf{82.94} & \textbf{84.16} & \textbf{83.60} & \textbf{82.53} & 76.67 & \textbf{77.38} \\
\bottomrule
\end{tabular*}
\end{table}

\begin{table}[!htbp]
\centering
\caption{DPG-Bench category-level results (\%). All metrics are higher-is-better; -- indicates unavailable results. \textbf{Bold} indicates the best among UMMs. `$*$ marks results reproduced by us, including the + SRR variant under AlphaGRPO. `+ SRR denotes inference-time self-reflective refinement.}
\label{tab:appendix-dpg}
\footnotesize
\setlength{\tabcolsep}{4pt}
\renewcommand{\arraystretch}{1.12}
\begin{tabular*}{\linewidth}{@{\extracolsep{\fill}}lcccccc@{}}
\toprule
Model & Global & Entity & Attribute & Relation & Other & Overall \\
\midrule
\midrule
\multicolumn{7}{l}{\textit{Generation-Only Models}} \\
\parbox[t]{0.39\linewidth}{\raggedright Hunyuan-DiT~\citep{hunyuandit}} & 84.59 & 80.59 & 88.01 & 74.36 & 86.41 & 78.87 \\
\parbox[t]{0.39\linewidth}{\raggedright PixArt-$\Sigma$~\citep{chen2024pixart}} & 86.89 & 82.89 & 88.94 & 86.59 & 87.68 & 80.54 \\
\parbox[t]{0.39\linewidth}{\raggedright DALLE3~\citep{dalle3}} & 90.97 & 89.61 & 88.39 & 90.58 & 89.83 & 83.50 \\
\parbox[t]{0.39\linewidth}{\raggedright SD3-medium~\citep{sd3}} & 87.90 & 91.01 & 88.83 & 80.70 & 88.68 & 84.08 \\
\parbox[t]{0.39\linewidth}{\raggedright FLUX.1-dev~\citep{flux}} & 82.10 & 89.50 & 88.70 & 91.10 & 89.40 & 84.00 \\
\parbox[t]{0.39\linewidth}{\raggedright OmniGen~\citep{omnigen}} & 87.90 & 88.97 & 88.47 & 87.95 & 83.56 & 81.16 \\
\midrule
\multicolumn{7}{l}{\textit{Unified Multimodal Models}} \\
\parbox[t]{0.39\linewidth}{\raggedright Show-o~\citep{showo}} & 79.33 & 75.44 & 78.02 & 84.45 & 60.80 & 67.27 \\
\parbox[t]{0.39\linewidth}{\raggedright EMU3~\citep{emu3}} & 85.21 & 86.68 & 86.84 & 90.22 & 83.15 & 80.60 \\
\parbox[t]{0.39\linewidth}{\raggedright TokenFlow-XL~\citep{tokenflow}} & 78.72 & 79.22 & 81.29 & 85.22 & 71.20 & 73.38 \\
\parbox[t]{0.39\linewidth}{\raggedright Janus~\citep{janus_original}} & 82.33 & 87.38 & 87.70 & 85.46 & 86.41 & 79.68 \\
\parbox[t]{0.39\linewidth}{\raggedright Janus Pro~\citep{janus}} & 86.90 & 88.90 & 89.40 & 89.32 & 89.48 & 84.19 \\
\parbox[t]{0.39\linewidth}{\raggedright BLIP3-o 4B~\citep{blip3o}} & -- & -- & -- & -- & -- & 79.36 \\
\parbox[t]{0.39\linewidth}{\raggedright BLIP3-o 8B~\citep{blip3o}} & -- & -- & -- & -- & -- & 81.60 \\
\parbox[t]{0.39\linewidth}{\raggedright UniWorld-V1~\citep{uniworld}} & 83.64 & 88.39 & 88.44 & 89.27 & 87.22 & 81.38 \\
\parbox[t]{0.39\linewidth}{\raggedright OmniGen2~\citep{omnigen2}} & 88.81 & 88.83 & 90.18 & 89.37 & 90.27 & 83.57 \\
\parbox[t]{0.39\linewidth}{\raggedright BAGEL$^{*}$~\citep{bagel}} & 87.85 & 90.58 & 90.71 & 89.95 & 90.54 & 84.93 \\
\parbox[t]{0.39\linewidth}{\raggedright AlphaGRPO$^{*}$~\citep{alphagrpo}} & \textbf{91.81} & 90.79 & 90.89 & 90.91 & 90.48 & 86.05 \\
\parbox[t]{0.39\linewidth}{\raggedright \quad + SRR~\citep{alphagrpo}} & 88.64 & 91.27 & 91.26 & 88.13 & 89.90 & 85.90 \\
\parbox[t]{0.39\linewidth}{\raggedright \textbf{Ours}$^{*}$} & 87.35 & \textbf{92.75} & \textbf{93.16} & \textbf{91.87} & \textbf{90.63} & \textbf{88.77} \\
\bottomrule
\end{tabular*}
\end{table}

\begin{table}[!htbp]
\centering
\caption{WISE results for open-weight models under the WISE\_Verified protocol, on a 0--1 scale. CoT denotes chain-of-thought prompting. All metrics are higher-is-better. \textbf{Bold} indicates the best among the listed models. $*$ marks results reproduced by us.}
\label{tab:appendix-wise}
\footnotesize
\setlength{\tabcolsep}{2pt}
\renewcommand{\arraystretch}{1.12}
\begin{tabular*}{\linewidth}{@{\extracolsep{\fill}}lccccccc@{}}
\toprule
Model & Culture & Time & Space & Biology & Physics & Chem. & Overall \\
\midrule
\parbox[t]{0.39\linewidth}{\raggedright SenseNova-U1-A3B-MoT (w/ CoT)~\citep{sensenova2026sensenovau1}} & \textbf{0.83} & \textbf{0.78} & \textbf{0.92} & \textbf{0.84} & \textbf{0.80} & \textbf{0.84} & \textbf{0.83} \\
\parbox[t]{0.39\linewidth}{\raggedright SenseNova-U1-8B-MoT (w/ CoT)~\citep{sensenova2026sensenovau1}} & 0.80 & 0.74 & 0.86 & 0.76 & 0.78 & 0.80 & 0.79 \\
\parbox[t]{0.39\linewidth}{\raggedright SenseNova-U1-A3B-MoT~\citep{sensenova2026sensenovau1}} & 0.75 & 0.63 & 0.74 & 0.68 & 0.77 & 0.68 & 0.72 \\
\parbox[t]{0.39\linewidth}{\raggedright SenseNova-U1-8B-MoT~\citep{sensenova2026sensenovau1}} & 0.69 & 0.60 & 0.74 & 0.63 & 0.72 & 0.69 & 0.68 \\
\parbox[t]{0.39\linewidth}{\raggedright BAGEL (w/ CoT)~\citep{bagel}} & 0.78 & 0.63 & 0.57 & 0.38 & 0.55 & 0.51 & 0.63 \\
\parbox[t]{0.39\linewidth}{\raggedright DeepGen 1.0~\citep{wang2026deepgen}} & 0.65 & 0.41 & 0.72 & 0.39 & 0.59 & 0.45 & 0.57 \\
\parbox[t]{0.39\linewidth}{\raggedright FLUX.2-dev~\citep{flux2}} & 0.67 & 0.57 & 0.66 & 0.37 & 0.53 & 0.38 & 0.57 \\
\parbox[t]{0.39\linewidth}{\raggedright Qwen-Image~\citep{qwenimage}} & 0.63 & 0.53 & 0.56 & 0.34 & 0.48 & 0.25 & 0.51 \\
\parbox[t]{0.39\linewidth}{\raggedright Z-Image~\citep{team2025zimage}} & 0.55 & 0.47 & 0.51 & 0.33 & 0.48 & 0.18 & 0.45 \\
\parbox[t]{0.39\linewidth}{\raggedright FLUX.2-klein-9B~\citep{flux2}} & 0.49 & 0.39 & 0.55 & 0.38 & 0.48 & 0.23 & 0.44 \\
\parbox[t]{0.39\linewidth}{\raggedright HunyuanImage-3.0~\citep{cao2025hunyuanimage}} & 0.53 & 0.39 & 0.48 & 0.31 & 0.45 & 0.24 & 0.44 \\
\parbox[t]{0.39\linewidth}{\raggedright Uniworld\_V1~\citep{uniworld}} & 0.52 & 0.49 & 0.55 & 0.23 & 0.40 & 0.17 & 0.43 \\
\parbox[t]{0.39\linewidth}{\raggedright FLUX.1-dev~\citep{flux}} & 0.52 & 0.40 & 0.53 & 0.18 & 0.38 & 0.24 & 0.42 \\
\parbox[t]{0.39\linewidth}{\raggedright SD-3.5-large~\citep{sd35}} & 0.49 & 0.41 & 0.44 & 0.30 & 0.38 & 0.21 & 0.40 \\
\parbox[t]{0.39\linewidth}{\raggedright FLUX.2-klein-4B~\citep{flux2}} & 0.44 & 0.37 & 0.47 & 0.32 & 0.39 & 0.33 & 0.40 \\
\parbox[t]{0.39\linewidth}{\raggedright SD-3-medium~\citep{sd3}} & 0.47 & 0.41 & 0.40 & 0.20 & 0.38 & 0.26 & 0.39 \\
\parbox[t]{0.39\linewidth}{\raggedright SD-3.5-medium~\citep{sd35}} & 0.48 & 0.38 & 0.38 & 0.18 & 0.39 & 0.20 & 0.38 \\
\parbox[t]{0.39\linewidth}{\raggedright FLUX.1-schnell~\citep{flux}} & 0.47 & 0.33 & 0.47 & 0.21 & 0.38 & 0.10 & 0.36 \\
\parbox[t]{0.39\linewidth}{\raggedright SD-XL-0.9~\citep{sdxl}} & 0.49 & 0.37 & 0.24 & 0.27 & 0.33 & 0.18 & 0.36 \\
\parbox[t]{0.39\linewidth}{\raggedright Janus-Pro-7B~\citep{janus}} & 0.37 & 0.35 & 0.28 & 0.28 & 0.40 & 0.23 & 0.33 \\
\parbox[t]{0.39\linewidth}{\raggedright SD-1.5~\citep{Rombach_2022_CVPR}} & 0.45 & 0.31 & 0.21 & 0.21 & 0.22 & 0.15 & 0.31 \\
\parbox[t]{0.39\linewidth}{\raggedright Janus-1.3B~\citep{janus_original}} & 0.32 & 0.28 & 0.18 & 0.23 & 0.34 & 0.18 & 0.27 \\
\parbox[t]{0.39\linewidth}{\raggedright Janus-Pro-1B~\citep{janus}} & 0.31 & 0.23 & 0.23 & 0.22 & 0.31 & 0.20 & 0.27 \\
\midrule
\parbox[t]{0.39\linewidth}{\raggedright BAGEL$^{*}$~\citep{bagel}} & 0.45 & 0.41 & 0.35 & 0.26 & 0.42 & 0.21 & 0.38 \\
\parbox[t]{0.39\linewidth}{\raggedright AlphaGRPO$^{*}$~\citep{alphagrpo}} & 0.45 & 0.47 & 0.39 & 0.27 & 0.42 & 0.22 & 0.39 \\
\parbox[t]{0.39\linewidth}{\raggedright \textbf{Ours}$^{*}$} & 0.51 & 0.47 & 0.32 & 0.29 & 0.44 & 0.17 & 0.41 \\
\bottomrule
\end{tabular*}
\end{table}
\clearpage
\endgroup

\end{document}